\documentclass[10pt,twocolumn,letterpaper]{article}
\usepackage{paperstyle}

\usepackage{cuted}

\usepackage{currfile}

\usepackage{caption}

\makeatletter
\newcommand{\myparagraph}{\@startsection{paragraph}{4}{\z@}{5pt}{-1em}{\normalfont\normalsize\bfseries}}
\makeatother

\usepackage{amsmath,amssymb}
\usepackage{mathtools}
\usepackage{booktabs}
\usepackage{multirow}
\usepackage{xspace}
\usepackage{bm}
\usepackage{xcolor}
\usepackage{colortbl}
\definecolor{gapgreen}{RGB}{46,160,67}
\newcommand{\gsw}[1]{{\setlength{\fboxsep}{0pt}\setlength{\fboxrule}{0.3pt}\fcolorbox{black!40}{gapgreen!#1}{\rule{0pt}{0.62em}\hspace{0.85em}}}}

\newcommand{\ours}{InHeRE\xspace}
\DeclareRobustCommand{\symqcam}{\includegraphics[scale=1.2]{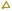}}
\DeclareRobustCommand{\symkcam}{\includegraphics[scale=1.2]{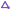}}
\DeclareRobustCommand{\symplus}{\raisebox{-0.22em}{\includegraphics[scale=0.9]{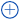}}}
\DeclareRobustCommand{\symkbox}{\raisebox{-0.19em}{\includegraphics[scale=0.9]{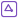}}}
\DeclareRobustCommand{\symqbox}{\raisebox{-0.19em}{\includegraphics[scale=0.9]{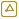}}}
\newcommand{\gry}[1]{\textcolor{gray}{#1}}
\newcommand{\D}{\mathbf{D}}

\newcommand{\W}{\mathbf{W}}
\newcommand{\q}{\mathbf{q}}
\newcommand{\kk}{\mathbf{k}}
\newcommand{\vv}{\mathbf{v}}
\newcommand{\x}{\mathbf{x}}

\newcommand{\uu}{\mathbf{u}}
\newcommand{\oo}{\mathbf{o}}

\makeatletter
\def\abstract{\iftoggle{pppagenumbers}{}{}\centerline{\large\bf Abstract}\vspace*{4pt}\noindent\it\ignorespaces}

\makeatother

\newcommand{\insupp}[1]{in \cref{#1}}
\newcommand{\suppref}[1]{\cref{#1}}
\newcommand{\thissupp}{the appendix}
\newenvironment{suppintro}{\par\noindent\ignorespaces}{\par}

\newcommand{\crvspace}[1]{\iftoggle{ppfinal}{\vspace{#1}}{}\ignorespaces}

\definecolor{linkblue}{rgb}{0.21,0.49,0.74}
\usepackage[pagebackref,breaklinks,colorlinks,allcolors=linkblue]{hyperref}

\title{
\vspace{-21pt}
Cameras Inside My Heads:\\In-Head Ray Encoding for Video Diffusion Transformers
}
\author{
Samuel Rota Bul\`o \quad Lorenzo Bertoni \quad Denis Rozumny \quad Duncan Zauss \quad Peter Kontschieder\\[6pt]
Meta Reality Labs
}

\begin{document}
\maketitle

\begin{strip}
\vspace{-43pt}\crvspace{-6pt}

\centering
\includegraphics[width=\linewidth]{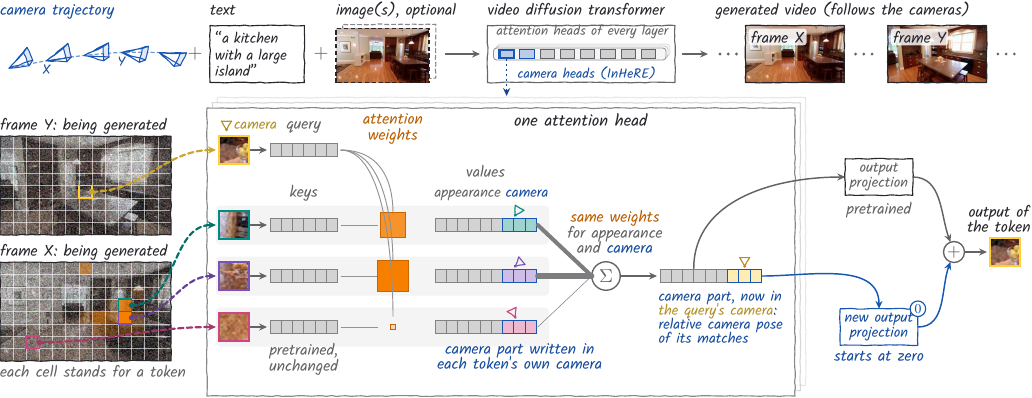}
\vspace{-15pt}
\captionsetup{hypcap=false}
\captionof{figure}{\textbf{Cameras inside my heads.} Top: a pretrained video diffusion transformer generates a video that follows a camera trajectory, from a text prompt and, optionally, one or more posed images. \ours provides a few attention heads of every layer with additional camera channels. Bottom: one of these heads on two frames being generated, from a RealEstate10K test clip.
A token of frame Y attends to the tokens of frame X (three shown), mostly to the tokens that show the same point of the scene (orange).
Every token has its own camera (colours) and transforms its camera channels by the pose of that camera. The same weights gather them together with the appearance channels, and the head transforms the result by the inverse pose of the query token's camera (yellow), so that only the relative camera pose of its matches remains. The camera never enters the attention logits, and the new output projection starts at zero.}
\captionsetup{hypcap=true}
\label{fig:\currfilebase}%
\end{strip}

\begin{abstract}
Camera control is commonly added to a pretrained video diffusion transformer by fine-tuning it to follow a prescribed camera trajectory.
Existing fine-tuning methods add relative camera encodings through a separate attention branch, which must learn its own attention from scratch, or absolute rays to the pretrained queries and keys, which ties attention to an arbitrary world frame.
Pretrained heads, however, already attend along cross-frame correspondences, so we let them carry the camera.
\ours (In-Head Ray Encoding) gives a few of these heads extra value channels expressed in per-token ray cameras, so that their attention delivers the relative camera transform of every match.
The camera never enters the attention logits, the model is unchanged at initialization, and its output is invariant to the world frame.
Across experiments on text-to-video, image-to-video and multi-image-to-video generation with three video backbones, \ours consistently follows the requested camera trajectories more closely than state-of-the-art camera encodings and adapts faster, without degrading video quality.
\vfill
\end{abstract}

\section{Introduction}
\label{sec:intro}

Video diffusion transformers trained on web-scale data~\cite{yang2025cogvideox,cosmos2025} synthesize realistic dynamic scenes, and a growing body of work fine-tunes them to follow a user-specified camera trajectory~\cite{he2024cameractrl,bahmani2024ac3d,bai2025recammaster,wang2024motionctrl,zhang2026ucpe}.
Such camera control requires the network to reason about how image tokens of different frames relate in 3D, which pretrained models only learned implicitly.
How the camera is \emph{represented} and \emph{where} it is injected therefore decides how much of this pretrained machinery the adaptation can reuse.

The dominant representation, per-pixel Pl\"ucker rays~\cite{sitzmann2021lfn,he2024cameractrl,bahmani2024ac3d}, is absolute.
It describes every ray in a world frame that is chosen arbitrarily, usually the first camera.
The same relative motion is then encoded differently for each choice, so the network must learn from data that these encodings are equivalent, and its output may still change with the choice.
Relative encodings remove this dependency by transforming queries and keys with per-token camera matrices, so that attention scores depend only on the relative transform between two tokens' cameras~\cite{miyato2024gta,li2025prope}. Those were devised for multi-view transformers trained from scratch, whose attention is learned together with the encoding.
UCPE~\cite{zhang2026ucpe} carries this idea over to fine-tuning by attaching one camera to every patch \emph{ray}, and reaches state-of-the-art camera control with a small spatial-attention adapter.
Like most adaptations of pretrained transformers~\cite{hu2022lora,zhang2023controlnet}, this adapter is placed \emph{in parallel}.
It computes its own attention over the tokens, with its own softmax, and adds its output to the residual stream through a zero-initialized projection.
We argue that a parallel placement ignores the most useful structure of the pretrained model.
To keep a generated scene consistent with the camera, every token must be related to the tokens of other frames that show the same surface, and the attention of a pretrained video model already concentrates on such geometrically consistent tokens (\cref{sec:analysis}).
A parallel branch cannot reuse these correspondences, because it computes its own attention from projections that it must learn from scratch.
The methods that do reach the pretrained heads overwrite low-frequency rotary bands~\cite{li2026rerope} or add absolute Pl\"ucker rays to the queries and keys~\cite{yin2026scope}.
The first gives up part of the pretrained positional encoding, and the second depends on the world frame, as Pl\"ucker rays do.

We present \ours (In-Head Ray Encoding), which encodes the camera in the pretrained attention heads, so that the correspondences they already find also deliver camera geometry.
Instead of a parallel branch, a few heads of every self-attention layer receive zero-initialized extra \emph{value} channels.
Each token writes these values in the coordinates of its own camera, and the head reads them back in the coordinates of the query token's camera (\cref{fig:teaser}).
The head's attention is left unchanged, so each match delivers the relative transform between the two tokens' cameras, as in relative encodings~\cite{miyato2024gta,li2025prope,zhang2026ucpe}.
The network is exactly the pretrained one at initialization, its output is invariant to the choice of world frame, and every pretrained channel and positional encoding is left untouched.
The mechanism is independent of the camera model.
We instantiate it with one virtual \emph{ray camera} per token, close to UCPE's, so that the comparisons isolate where the camera enters.
We also study a variant with one ray camera per source frame, as video autoencoders merge several frames into one latent~\cite{yang2025cogvideox,cosmos2025}. 

We evaluate \ours on image-to-video (\cref{sec:scope}), text-to-video (\cref{sec:ucpe_setup}) and multi-image-to-video generation (\cref{sec:i2v}) with three backbones.
In all three tasks, \ours follows the requested trajectories markedly more closely than the alternatives, adapts faster and preserves video quality.
An analysis of the trained models (\cref{sec:analysis}) shows that the camera heads read the camera with pretrained attention focused on true correspondences, whereas a parallel branch learns attention close to uniform.
Camera logits bring no gain in final accuracy, and per-frame ray cameras help where the camera moves within a latent.

\section{Related Work}
\label{sec:related}

\ours relates to three lines of work: camera-controlled video generation, camera encodings for attention, and the adaptation of pretrained transformers.

\myparagraph{Camera-controlled video generation.}
Early methods condition U-Net video models on camera poses through extra layers or ray embeddings~\cite{wang2024motionctrl,he2024cameractrl}.
With video diffusion transformers~\cite{peebles2023dit,yang2025cogvideox,cosmos2025,nvidia2026cosmos3}, camera control has been added through ControlNet-style adapters~\cite{bahmani2024ac3d,bahmani2025vd3d}, by adding projected camera parameters to the token features~\cite{bai2025recammaster}, or through attention adapters with relative encodings~\cite{zhang2026ucpe}.
Another line conditions on renderings of an estimated 3D scene~\cite{ren2025gen3c}.
We focus on methods that fine-tune a pretrained model to take the camera itself as input, which also serve text-to-video generation without reference geometry.

\myparagraph{Absolute and relative camera encodings.}
Absolute encodings feed camera parameters~\cite{bai2025recammaster} or Pl\"ucker rays~\cite{sitzmann2021lfn,he2024cameractrl,bahmani2024ac3d} expressed in a reference frame, typically the first camera, which makes the representation depend on an arbitrary choice.
The same relative motion then has many encodings, and with several posed images no camera is a natural reference.
Relative encodings follow the success of rotary embeddings~\cite{su2024roformer}.
In multi-view transformers trained from scratch, GTA~\cite{miyato2024gta} transforms queries, keys and values by per-view rigid transforms so that attention depends on relative poses, and PRoPE~\cite{li2025prope} uses full projection matrices to include intrinsics.
UCPE~\cite{zhang2026ucpe} assigns a camera to every ray and applies the resulting relative encoding in a parallel attention adapter.
RayRoPE~\cite{wu2026rayrope} encodes rays with multi-frequency projective rotations for multi-view attention, ReRoPE~\cite{li2026rerope} repurposes low-frequency bands of a pretrained video model's rotary embedding for relative camera control, and MeRoPE~\cite{qiao2026merope} adds metric rotary phases on ray frames in a parallel adapter.
URoPE~\cite{xie2026urope} projects points sampled along each key ray into the query image and applies 2D rotary embeddings there, an intrinsics-aware relative encoding, while G-ray~\cite{zhang2026gray} parameterizes rotary phases by camera-local ray angles to make attention invariant to the projection model.
SCoPE~\cite{yin2026scope} adds projected absolute Pl\"ucker rays to the pretrained queries and keys of all heads and fine-tunes the backbone, so that camera geometry enters the pretrained logits through content--ray and ray--ray terms.
The content--ray terms depend on the choice of world frame.
\ours uses the value path of the rigid relative transforms of GTA and UCPE, but in new value channels of the pretrained heads, read with their own attention, rather than in a separate branch, the pretrained rotary bands, or the pretrained queries and keys.
Its output is exactly invariant to the world frame, and pretrained channels stay untouched.

\myparagraph{Adapting pretrained transformers.}
Zero-initialized residual branches preserve a pretrained model at the start of fine-tuning~\cite{zhang2023controlnet,hu2022lora}.
AC3D~\cite{bahmani2024ac3d} probes a pretrained video transformer and restricts camera conditioning to the layers that encode camera pose.
We instead choose where the camera enters within a layer, inside the attention of pretrained heads.
Parallel attention adapters inherit this property but compute a separate attention distribution.
\ours also starts from the pretrained model but reuses its attention.
Its value channels leave through a zero-initialized projection and never enter the logits.

\section{Method}
\label{sec:method}

After recalling self-attention and relative camera encodings (\cref{sec:prelim}), we discuss where camera information should enter a pretrained video transformer (\cref{sec:where}) and introduce in-head camera values (\cref{sec:inhead}) and ray cameras (\cref{sec:perray}).

\begin{figure}[t]
\centering
\includegraphics[width=\linewidth]{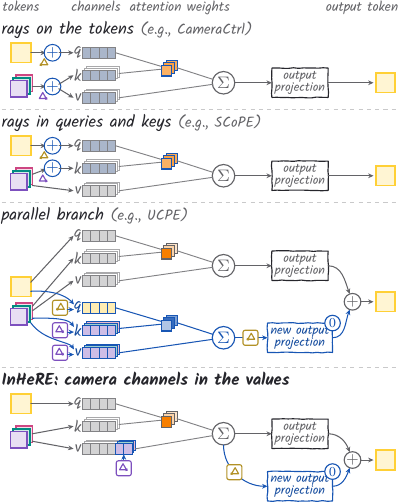}
\caption{\textbf{Where the camera enters a self-attention layer.} One head per row, coloured as in \cref{fig:teaser} (query camera~\symqcam, key camera~\symkcam, new parts blue, 0: zero-initialized). Absolute: \symplus{} adds world-frame rays to the tokens (\eg, \mbox{CameraCtrl}) or to queries and keys (\eg, SCoPE), changing the pretrained attention. Relative: \symkbox{} and \symqbox{} express features in a key's or the query's camera. A parallel branch (\eg, UCPE) does so with its own attention, learned from scratch, and \mbox{\ours} only for camera values, gathered by the pretrained attention.}
\label{fig:arch}
\crvspace{-0.9em}
\end{figure}

\subsection{Preliminaries}
\label{sec:prelim}

A video diffusion transformer~\cite{peebles2023dit,yang2025cogvideox} patchifies the latent video into $N$ tokens $\x_a\in\mathbb{R}^{C}$, one per spatial patch of each latent frame.
Head $h$ of a self-attention layer~\cite{vaswani2017attention} projects them to queries, keys and values $\q_a^h,\kk_a^h,\vv_a^h\in\mathbb{R}^{d}$, applies normalization and positional rotations (\eg, 3D RoPE~\cite{su2024roformer}), and computes
\begin{equation}
\oo_a^h\coloneqq\sum_b A^h_{ab}\,\vv_b^h,\quad A^h_{ab}\coloneqq\operatorname*{softmax}_b\Big(\tfrac{1}{\sqrt d}\,\q_a^{h\top}\kk_b^h\Big).
\label{eq:attn}
\end{equation}
Head outputs are concatenated and projected to $C$ channels.

\myparagraph{Cameras.}
Let frame $f$ have camera-to-world pose $\mathbf{P}_f\in SE(3)$.
Since a token is a patch, it observes the scene along the viewing ray of that patch.
A camera model maps the patch centre to a unit ray $\uu_p$ in camera coordinates.
For a token $a$ we write $\D_a\in SE(3)$ for a world-to-camera transform attached to it, built from the pose of its frame and the ray of its patch (\cref{sec:perray}), so that a point with world coordinates $\mathbf{x}$ has coordinates $\D_a\mathbf{x}$ in the camera of $a$.
Then $\D_{ab}\coloneqq\D_a\D_b^{-1}$ maps coordinates in the camera of token $b$ to those in the camera of token $a$.

\myparagraph{Relative camera encodings.}
GTA~\cite{miyato2024gta}, PRoPE~\cite{li2025prope} and UCPE~\cite{zhang2026ucpe} split $d_c$ attention channels into 4-dimensional blocks and transform every block of a query by $\D_a^\top$ and every block of a key or value by $\D_b^{-1}$, and transform outputs back by $\D_a$.
The camera part of the logit then reads $\q_a^\top\D_{ab}\kk_b$ and the output gathers $\sum_bA_{ab}\D_{ab}\vv_b$.
Both depend only on the relative transforms $\D_{ab}$ and are unchanged when all cameras are moved by the same rigid transform.
GTA and PRoPE use one transform per frame, possibly with intrinsics.
UCPE uses one \emph{ray frame} per token, with the $z$-axis along the token's ray in world coordinates, and applies the encoding in a separate attention branch next to the pretrained self-attention, with its own queries, keys, values and softmax, whose output joins the residual stream through a zero-initialized projection (\cref{fig:arch}).

\subsection{Where should camera information enter?} 
\label{sec:where}
A parallel branch computes new attention weights from new projections and leaves the pretrained weights $A^h$ of \cref{eq:attn} untouched.
However, the latter weights already encode what camera control needs, \ie which tokens of other frames show the same surface as token $a$ (\cref{sec:analysis}).
Relative camera values gathered with these weights, $\sum_bA^h_{ab}\D_{ab}\vv^{c}_b$, deliver the geometry of exactly these correspondences, by providing for every match $b$ of token $a$, a feature of $b$ expressed in the camera of $a$ (\cref{fig:arch}).
A parallel branch must instead learn from scratch which tokens to read, without access to the pretrained matches.
Its attention stays far from these matches in our experiments, and the camera it delivers spreads over the frame (\cref{fig:analysis}).
We therefore keep the pretrained attention and attach the camera to what it gathers.

\subsection{In-head camera values}
\label{sec:inhead}

Let $\mathcal{H}_c$ be the first $H_c$ heads of every self-attention layer.
Each head $h\in\mathcal{H}_c$ receives $d_c$ extra value channels $\vv^{c}_b\coloneqq\W^{c}_{v}\x_b$, where $\x$ is the same normalized and modulated input that feeds the pretrained projections.
Every token writes them in its own camera, and the head reads them with its own attention weights $A_{ab}$ of \cref{eq:attn} in the camera of the query token (we omit the head index),
\begin{equation}
\oo^{c}_a\coloneqq\sum_b A_{ab}\,\D_{ab}\,\vv^{c}_b,
\label{eq:channels}
\end{equation}
where $\D_{ab}$ acts blockwise on groups of 4 channels.
A new layer projects the camera outputs of all camera heads to the residual stream, next to the pretrained output,
\begin{equation}
\Delta\mathbf{y}_a\coloneqq\W^{c}_{o}\big[\oo^{c,h}_a\big]_{h\in\mathcal{H}_c}.
\label{eq:inhead}
\end{equation}
In practice, values are transformed by $\D_b^{-1}$ before the attention and its output by $\D_a$ after it, so relative transforms are never formed explicitly.
The camera channels are appended to their head's values, with zero query channels, so that one attention call with head dimension $d+d_c$ and the pretrained scale $d^{-1/2}$ computes both outputs (a kernel's default scale $(d+d_c)^{-1/2}$ would change the attention).

\myparagraph{Starting from the pretrained model.}
We initialize $\W^{c}_{o}\coloneqq\mathbf{0}$ and $\W^{c}_{v}$ randomly, so $\Delta\mathbf{y}=\mathbf{0}$ and the network starts as the pretrained model, while $\W^{c}_{o}$ receives gradients from the first step.
The camera never enters the attention logits, yet the attention still adapts, through the gradients of the camera outputs when the backbone is fine-tuned and through the camera information that later layers read (\cref{sec:analysis}).

\myparagraph{World-frame invariance.}
Moving all cameras by a rigid transform $\mathbf{T}$ replaces $\D$ with $\D\mathbf{T}^{-1}$, which leaves every $\D_{ab}=\D_a\mathbf{T}^{-1}\mathbf{T}\D_b^{-1}$ unchanged.
The attention of the first layer does not depend on the cameras, and its camera output depends on them only through $\D_{ab}$.
By induction over the layers, the attention and output of every layer, and hence the output of the network, do not depend on the world frame.

\myparagraph{Cost.}
Per layer, the $H_c$ camera heads add $2\,C H_c d_c$ parameters ($\W^c_v$, $\W^c_o$), $4\,C H_c d_c$ FLOPs per token for these projections and $2\,N H_c d_c$ for gathering the camera values, and no queries, keys or logits.
In all our experiments, $H_c=H/4$ and $d_c=d/2$, and since $Hd=C$, each term is $1/16$ of the self-attention layer.

\subsection{Per-token ray cameras} 
\label{sec:perray}

Video autoencoders compress time.
In all backbones we use, the first latent encodes frame 0 and every following latent encodes four frames.
As UCPE, \ours gives every token the camera of the last source frame of its latent, but as a virtual camera centred at that camera's centre with its $z$-axis along the token's ray.
For a frame with pose $\mathbf{P}_j$ and a patch ray $\uu_p$,
\begin{equation}
\D_{p,j}\coloneqq\begin{bmatrix}\mathbf{L}(\uu_p)^\top & \mathbf{0}\\ \mathbf{0}^\top & 1\end{bmatrix}\mathbf{P}_j^{-1},
\label{eq:raycam}
\end{equation}
where $\mathbf{L}(\uu)\coloneqq\mathbf{I}+[\mathbf{n}]_\times+[\mathbf{n}]_\times^2/(1+u_z)$, $\mathbf{n}\coloneqq\mathbf{e}_z\times\uu$, is the smallest rotation taking the optical axis onto $\uu$.
The smallest rotation ties the roll of every virtual camera to the real camera, varies smoothly across the image and leaves the principal ray with the real camera's orientation.
It is defined for all rays except one pointing straight backwards.
Intrinsics enter only through the ray directions, so all relative transforms remain rigid.
Pixels without a valid ray receive zero matrices and contribute no camera channels.
The relative transforms carry the translations of the trajectory in the units of the training data, so the camera values convey how far the camera moves relative to the scene as well as how it turns.
Each task uses its own units (\cref{sec:experiments}).

\myparagraph{Per-frame variant.}
A token summarizes rays seen at four instants, which one camera describes only approximately when the camera moves or turns within a latent.
In this variant, each token receives a ray camera $\D_{p,j}$ per source frame $j$ of its latent (frame 0 repeated for the first latent), and the $d_c$ camera channels are split into four groups, group $j$ transformed by $\D_{p,j}$, so the head delivers the relative transforms of all four source frames with the same parameters.

\section{Experiments}
\label{sec:experiments}
We add camera control to pretrained video models for three tasks that differ in their conditioning: image-to-video (\cref{sec:scope}), text-to-video (\cref{sec:ucpe_setup}) and generation from one or several posed images (\cref{sec:i2v}).

\myparagraph{Metrics.}
In all tasks, we report, against the requested trajectory, the relative-pose AUC used to benchmark structure from motion~\cite{pan2024glomap} at 5$^\circ$ and 30$^\circ$, which depends neither on the world frame nor on the scale of either trajectory, nor on how far the camera moves.
Like GLOMAP for sequential data, we therefore also report the AUC of camera-position errors (PosAUC) after a robust scale fit, at 5\% and 10\% of the requested path length.
For text-to-video (\cref{sec:ucpe_setup}), we also keep UCPE's own errors, summed over frames (RotErr$_\Sigma$, TransErr$_\Sigma$, CamMC$_\Sigma$), to compare with its published results.
Metrics whose definitions differ carry distinct names.
Video quality is measured by FVD~\cite{unterthiner2018fvd}, FID~\cite{heusel2017fid} and the text--video CLIP score (CLIP-T)~\cite{radford2021clip}.
Gray rows evaluate the real test videos, which follow the requested trajectories by construction, and thus show the accuracy limit of the pose estimator.
Definitions, further metrics, confidence intervals, standard deviations and per-clip comparisons are \insupp{sec:supp_metrics,sec:supp_native,sec:supp_cosmos}.

\subsection{Image-to-video}
\label{sec:scope}
Following SCoPE~\cite{yin2026scope}, with its public code, we fine-tune a 5B image-to-video backbone together with each camera module.
SCoPE adds absolute Pl\"ucker rays to the queries and keys of all heads, so it is the closest alternative that also acts inside the pretrained heads.

\myparagraph{Protocol.} 
We compare six camera modules: Pl\"ucker rays of the source frames of each latent, mapped by a zero-initialized MLP and added to the input of every block as in CameraCtrl, UCPE's parallel adapter (compression 8), the same adapter with PRoPE's per-frame projective encoding, SCoPE's released module, ReRoPE's projective camera blocks in the rotary channels of every head~\cite{li2026rerope}, and \ours with 6 of the 24 heads, with one ray camera per token or, in the per-frame variant, per source frame.
Each is trained together with the self-attention, normalization and feed-forward weights for 10k iterations at batch size 8, on RealEstate10K~\cite{zhou2018re10k}, DL3DV~\cite{ling2024dl3dv} and the pinhole clips of PanShot~\cite{zhang2026ucpe}.
ReRoPE is also trained with the recipe of its paper.
All methods receive the same trajectories, normalized per clip by an estimated near depth, in training and at test time, so only the camera module differs.
We generate from the first frame, the caption and the trajectory of 500 clips of the official RealEstate10K test split and of the 89 pinhole test clips of PanShot. Details are \insupp{sec:supp_scope}.

\begin{table*}[t]
\centering
\caption{\textbf{Image-to-video} (fine-tuned 5B backbone). All models are trained by us, and only the camera module differs (Params), except for ReRoPE with the recipe of its paper. Pose and position AUC against the requested trajectories (\cref{sec:experiments}). Gray: SCoPE's released 14B model (more data) and the pose estimator on the real videos. Bold: best. Shading, paired bootstrap over test clips: \gsw{30}~not significantly worse than the best ($p\geq0.05$), \gsw{20}~$p<0.05$, \gsw{10}~$p<0.01$, \gsw{0}~$p<0.001$.}
\label{tab:scope}
\resizebox{\textwidth}{!}{%
\begin{tabular}{lccccccccccccccc}
\toprule
& \multicolumn{7}{c}{RealEstate10K (500 test clips)} & \multicolumn{7}{c}{PanShot (89 pinhole test clips)} & \\
\cmidrule(lr){2-8}\cmidrule(lr){9-15}
& \multicolumn{2}{c}{Pose AUC$\uparrow$} & \multicolumn{2}{c}{Pos.\ AUC$\uparrow$} & & & & \multicolumn{2}{c}{Pose AUC$\uparrow$} & \multicolumn{2}{c}{Pos.\ AUC$\uparrow$} & & & & \\
\cmidrule(lr){2-3}\cmidrule(lr){4-5}\cmidrule(lr){9-10}\cmidrule(lr){11-12}
Method & @5$^\circ$ & @30$^\circ$ & @5\% & @10\% & FVD$\downarrow$ & FID$\downarrow$ & CLIP-T$\uparrow$ & @5$^\circ$ & @30$^\circ$ & @5\% & @10\% & FVD$\downarrow$ & FID$\downarrow$ & CLIP-T$\uparrow$ & Params \\
\midrule
Pl\"ucker rays (CameraCtrl-style) & 7.2 & 57.4 & 16.5 & 34.4 & 77.3 & 8.93 & \cellcolor{gapgreen!30}\textbf{24.85} & 6.0 & 43.4 & 14.6 & 30.8 & \cellcolor{gapgreen!30}426.0 & \cellcolor{gapgreen!30}40.18 & \cellcolor{gapgreen!30}25.92 & 47.7M \\
PRoPE~\cite{li2025prope} & 21.9 & 76.7 & 33.4 & 56.1 & \cellcolor{gapgreen!30}\textbf{63.3} & \cellcolor{gapgreen!30}\textbf{8.11} & \cellcolor{gapgreen!30}24.84 & 13.1 & 54.7 & 21.9 & 41.4 & \cellcolor{gapgreen!30}393.3 & \cellcolor{gapgreen!30}40.84 & \cellcolor{gapgreen!30}25.91 & 141.7M \\
UCPE~\cite{zhang2026ucpe} & 28.7 & 81.1 & 44.1 & 65.6 & \cellcolor{gapgreen!30}66.0 & \cellcolor{gapgreen!20}8.52 & \cellcolor{gapgreen!20}24.79 & 17.5 & \cellcolor{gapgreen!20}59.5 & \cellcolor{gapgreen!10}28.9 & \cellcolor{gapgreen!10}49.0 & \cellcolor{gapgreen!30}416.9 & \cellcolor{gapgreen!30}41.16 & \cellcolor{gapgreen!30}\textbf{25.95} & 141.7M \\
SCoPE~\cite{yin2026scope} & 12.7 & 70.7 & 26.7 & 49.1 & \cellcolor{gapgreen!30}70.2 & \cellcolor{gapgreen!10}8.77 & \cellcolor{gapgreen!30}24.81 & 7.3 & 51.1 & 18.8 & 36.5 & \cellcolor{gapgreen!30}438.0 & \cellcolor{gapgreen!30}41.49 & \cellcolor{gapgreen!30}25.93 & 82.9M \\
ReRoPE~\cite{li2026rerope}, shared recipe & 8.9 & 63.4 & 18.5 & 38.1 & 87.1 & 9.19 & \cellcolor{gapgreen!30}24.82 & 5.8 & 48.1 & 14.5 & 32.2 & \cellcolor{gapgreen!30}438.1 & \cellcolor{gapgreen!10}44.09 & \cellcolor{gapgreen!30}\textbf{25.95} & 0 \\
ReRoPE~\cite{li2026rerope}, its paper's recipe & 2.2 & 36.7 & 10.2 & 21.9 & 98.9 & 9.84 & \cellcolor{gapgreen!30}24.80 & 1.3 & 24.9 & 9.1 & 19.6 & 493.8 & 47.47 & \cellcolor{gapgreen!20}25.79 & 0 \\
\ours & \cellcolor{gapgreen!30}\textbf{38.2} & \cellcolor{gapgreen!30}\textbf{85.2} & \cellcolor{gapgreen!30}\textbf{51.7} & \cellcolor{gapgreen!30}\textbf{71.6} & \cellcolor{gapgreen!30}65.6 & \cellcolor{gapgreen!30}8.50 & \cellcolor{gapgreen!30}24.81 & \cellcolor{gapgreen!30}\textbf{23.4} & \cellcolor{gapgreen!30}\textbf{63.2} & \cellcolor{gapgreen!30}\textbf{34.4} & \cellcolor{gapgreen!30}\textbf{54.6} & \cellcolor{gapgreen!30}426.0 & \cellcolor{gapgreen!30}40.44 & \cellcolor{gapgreen!30}25.88 & 70.8M \\
\ours, per-frame cameras & 35.4 & \cellcolor{gapgreen!10}84.0 & 49.0 & 69.3 & \cellcolor{gapgreen!30}66.1 & \cellcolor{gapgreen!20}8.58 & \cellcolor{gapgreen!30}24.81 & \cellcolor{gapgreen!30}20.4 & \cellcolor{gapgreen!30}61.0 & \cellcolor{gapgreen!30}34.3 & \cellcolor{gapgreen!30}52.6 & \cellcolor{gapgreen!30}\textbf{386.3} & \cellcolor{gapgreen!30}\textbf{40.13} & \cellcolor{gapgreen!30}25.90 & 70.8M \\
\midrule
\gry{SCoPE 14B (released)} & \gry{19.5} & \gry{73.8} & \gry{35.6} & \gry{58.3} & \gry{60.3} & \gry{8.18} & \gry{24.78} & \gry{8.5} & \gry{49.5} & \gry{21.6} & \gry{38.9} & \gry{408.8} & \gry{41.12} & \gry{25.90} & -- \\
\gry{Real test videos} & \gry{71.0} & \gry{92.0} & \gry{77.9} & \gry{86.3} & -- & -- & -- & \gry{49.4} & \gry{72.8} & \gry{58.1} & \gry{69.5} & -- & -- & -- & -- \\
\bottomrule
\end{tabular}}
\crvspace{-0.9em}
\end{table*}

\myparagraph{Results.}
\ours is the most accurate method on both test sets, at statistically equal video quality (\cref{tab:scope}).
It triples SCoPE's AUC@5 and raises UCPE's by a third on both test sets, and it also places the camera more accurately, with a position AUC 17--19\% higher than UCPE's and almost twice SCoPE's.
PRoPE's per-frame encoding in UCPE's adapter is less accurate than UCPE's per-ray encoding, absolute Pl\"ucker rays are the least accurate, and SCoPE's released 14B model, nearly three times larger and trained on more data, is less accurate than \ours.
ReRoPE, which changes the pretrained heads at initialization, is less accurate than UCPE on both test sets and has a higher FID than every other model trained with the shared recipe, and the recipe of its paper makes it less accurate still.
Per-frame ray cameras do not help here (\cref{sec:analysis}).

\subsection{Text-to-video}
\label{sec:ucpe_setup}

Following UCPE~\cite{zhang2026ucpe}, with its public code, we train camera modules on a frozen 1.3B text-to-video backbone, the regime for which UCPE was designed.

\myparagraph{Protocol.}
All methods train for 10k iterations on the 47{,}920 PanShot training clips, and are tested on the 272 PanShot test clips and on 100 RealEstate10K trajectories generated from the caption alone.
On RealEstate10K, the $\Sigma$ errors are computed only at frames 0, 4, \dots, 60, the last frame of each latent, whereas the pose and position AUC use all 81 frames.
Since the camera metrics compare trajectories relative to their first frame, no method receives UCPE's absolute orientation map, which fixes the initial orientation of the camera with respect to gravity.
We compare with the results that UCPE reports without this absolute orientation control (\cref{tab:ucpe}).
\ours uses $H_c=3$ camera heads.
Details are \insupp{sec:supp_impl}.

\begin{table*}[t]
\centering
\caption{\textbf{Text-to-video} (1.3B backbone). Top: frozen backbone. Bottom: self-attention, normalization and feed-forward weights fine-tuned as well. Per-frame: one ray camera per source frame. Pose AUC at 5$^\circ$ and 30$^\circ$, position AUC at 5\% and 10\% of the path length, pose errors summed over frames ($\Sigma$, rotations in radians, translations normalized). $\dagger$:~reported by UCPE~\cite{zhang2026ucpe} without absolute orientation control. RealEstate10K trajectories are generated from text alone, so video quality is the Q-Align score (VQ)~\cite{wu2024qalign}. Bold: best per block. Shading, paired bootstrap over test clips against the best of our trained models in each block: \gsw{30}~not significantly worse ($p\geq0.05$), \gsw{20}~$p<0.05$, \gsw{10}~$p<0.01$, \gsw{0}~$p<0.001$. $\dagger$ rows are not tested.}
\label{tab:ucpe}
\resizebox{\textwidth}{!}{%
\begin{tabular}{lcccccccccccccccccc}
\toprule
& \multicolumn{9}{c}{PanShot} & \multicolumn{8}{c}{RealEstate10K} & \\
\cmidrule(lr){2-10}\cmidrule(lr){11-18}
& \multicolumn{2}{c}{Pose AUC$\uparrow$} & \multicolumn{2}{c}{Pos.\ AUC$\uparrow$} & \multicolumn{3}{c}{$\Sigma$ errors$\downarrow$} & & & \multicolumn{2}{c}{Pose AUC$\uparrow$} & \multicolumn{2}{c}{Pos.\ AUC$\uparrow$} & \multicolumn{3}{c}{$\Sigma$ errors$\downarrow$} & & \\
\cmidrule(lr){2-3}\cmidrule(lr){4-5}\cmidrule(lr){6-8}\cmidrule(lr){11-12}\cmidrule(lr){13-14}\cmidrule(lr){15-17}
Method & @5$^\circ$ & @30$^\circ$ & @5\% & @10\% & Rot & Trans & CamMC & FVD$\downarrow$ & FID$\downarrow$ & @5$^\circ$ & @30$^\circ$ & @5\% & @10\% & Rot & Trans & CamMC & VQ$\uparrow$ & Params \\
\midrule
\multicolumn{19}{l}{\emph{Frozen backbone}} \\
CameraCtrl$^\dagger$~\cite{he2024cameractrl} & -- & -- & -- & -- & -- & -- & -- & -- & -- & -- & -- & -- & -- & 1.17 & 3.96 & 4.59 & 0.734 & -- \\
AC3D$^\dagger$~\cite{bahmani2024ac3d} & -- & -- & -- & -- & -- & -- & -- & -- & -- & -- & -- & -- & -- & 0.62 & 2.11 & 2.43 & 0.821 & -- \\
ReCamMaster$^\dagger$~\cite{bai2025recammaster} & -- & -- & -- & -- & 10.89 & 31.44 & 37.38 & 555.5 & 69.91 & -- & -- & -- & -- & 1.10 & 5.64 & 6.15 & 0.972 & 354M \\
CameraCtrl (DiT)$^\dagger$ & -- & -- & -- & -- & 17.04 & 35.09 & 46.10 & 593.1 & 67.83 & -- & -- & -- & -- & 2.22 & 7.42 & 8.67 & \textbf{0.989} & 1.5B \\
UCPE$^\dagger$~\cite{zhang2026ucpe} & -- & -- & -- & -- & 4.29 & 13.46 & 15.94 & 569.3 & 66.22 & -- & -- & -- & -- & 0.56 & 1.25 & 1.58 & 0.969 & 35.5M \\
\midrule
UCPE (retrained) & 10.6 & 57.8 & 19.8 & 39.7 & \cellcolor{gapgreen!20}4.37 & \cellcolor{gapgreen!10}14.16 & \cellcolor{gapgreen!10}16.72 & \cellcolor{gapgreen!30}550.4 & \cellcolor{gapgreen!30}\textbf{64.63} & 9.8 & 67.2 & 19.6 & 40.2 & \cellcolor{gapgreen!30}0.66 & 1.56 & \cellcolor{gapgreen!10}1.94 & 0.967 & 35.5M \\
\ours & 15.5 & \cellcolor{gapgreen!30}61.6 & 26.4 & 46.9 & \cellcolor{gapgreen!30}3.62 & \cellcolor{gapgreen!30}\textbf{12.77} & \cellcolor{gapgreen!30}14.98 & \cellcolor{gapgreen!30}548.2 & \cellcolor{gapgreen!30}65.46 & \cellcolor{gapgreen!30}18.9 & \cellcolor{gapgreen!30}73.4 & \cellcolor{gapgreen!30}29.6 & \cellcolor{gapgreen!20}51.5 & \cellcolor{gapgreen!30}0.45 & \cellcolor{gapgreen!30}1.19 & \cellcolor{gapgreen!30}1.44 & \cellcolor{gapgreen!30}0.976 & 17.7M \\
\ours, per-frame cameras & \cellcolor{gapgreen!30}\textbf{19.0} & \cellcolor{gapgreen!30}\textbf{62.5} & \cellcolor{gapgreen!30}\textbf{30.7} & \cellcolor{gapgreen!30}\textbf{50.9} & \cellcolor{gapgreen!30}\textbf{3.53} & \cellcolor{gapgreen!30}12.83 & \cellcolor{gapgreen!30}\textbf{14.91} & \cellcolor{gapgreen!30}\textbf{540.7} & \cellcolor{gapgreen!30}65.72 & \cellcolor{gapgreen!30}\textbf{19.7} & \cellcolor{gapgreen!30}\textbf{75.7} & \cellcolor{gapgreen!30}\textbf{32.9} & \cellcolor{gapgreen!30}\textbf{54.5} & \cellcolor{gapgreen!30}\textbf{0.41} & \cellcolor{gapgreen!30}\textbf{1.07} & \cellcolor{gapgreen!30}\textbf{1.30} & 0.970 & 17.7M \\
\midrule
\multicolumn{19}{l}{\emph{Fine-tuned backbone}} \\
UCPE (retrained) & 18.4 & \cellcolor{gapgreen!10}63.1 & 29.0 & 49.6 & \cellcolor{gapgreen!30}3.54 & \cellcolor{gapgreen!20}12.76 & \cellcolor{gapgreen!30}14.84 & \cellcolor{gapgreen!30}\textbf{535.2} & \cellcolor{gapgreen!30}62.44 & \cellcolor{gapgreen!10}20.9 & \cellcolor{gapgreen!20}76.4 & 32.9 & 55.2 & \cellcolor{gapgreen!30}0.65 & \cellcolor{gapgreen!20}1.18 & \cellcolor{gapgreen!30}1.57 & \cellcolor{gapgreen!30}\textbf{0.977} & 35.5M \\
\ours & \cellcolor{gapgreen!30}25.2 & \cellcolor{gapgreen!30}\textbf{66.2} & \cellcolor{gapgreen!30}37.6 & \cellcolor{gapgreen!30}56.9 & \cellcolor{gapgreen!30}3.50 & \cellcolor{gapgreen!30}11.34 & \cellcolor{gapgreen!30}13.50 & \cellcolor{gapgreen!30}549.1 & \cellcolor{gapgreen!30}62.82 & \cellcolor{gapgreen!30}26.4 & \cellcolor{gapgreen!30}79.7 & \cellcolor{gapgreen!30}41.1 & \cellcolor{gapgreen!30}62.1 & \cellcolor{gapgreen!10}0.40 & \cellcolor{gapgreen!30}0.78 & \cellcolor{gapgreen!30}1.04 & \cellcolor{gapgreen!20}0.973 & 17.7M \\
\ours, per-frame cameras & \cellcolor{gapgreen!30}\textbf{26.8} & \cellcolor{gapgreen!30}65.8 & \cellcolor{gapgreen!30}\textbf{39.1} & \cellcolor{gapgreen!30}\textbf{57.7} & \cellcolor{gapgreen!30}\textbf{3.44} & \cellcolor{gapgreen!30}\textbf{11.19} & \cellcolor{gapgreen!30}\textbf{13.30} & \cellcolor{gapgreen!30}571.4 & \cellcolor{gapgreen!30}\textbf{62.30} & \cellcolor{gapgreen!30}\textbf{28.9} & \cellcolor{gapgreen!30}\textbf{80.8} & \cellcolor{gapgreen!30}\textbf{44.3} & \cellcolor{gapgreen!30}\textbf{65.1} & \cellcolor{gapgreen!30}\textbf{0.33} & \cellcolor{gapgreen!30}\textbf{0.77} & \cellcolor{gapgreen!30}\textbf{0.98} & \cellcolor{gapgreen!30}0.975 & 17.7M \\
\midrule
\gry{Real test videos} & \gry{54.8} & \gry{80.3} & \gry{66.3} & \gry{77.9} & \gry{1.29} & \gry{7.11} & \gry{7.84} & -- & -- & -- & -- & -- & -- & -- & -- & -- & -- & -- \\
\bottomrule
\end{tabular}}
\crvspace{-0.9em}
\end{table*}

\myparagraph{Results.}
With half the camera parameters, \ours is more accurate than UCPE and than every method reported by UCPE on both test sets, at comparable video quality (\cref{tab:ucpe}).
The $\Sigma$ errors are means of per-clip sums and are dominated by a few clips with very large errors (the 5\% worst clips carry up to 60\% of a model's summed RotErr$_\Sigma$), whereas the bounded AUC is not.
Per clip, \ours has a lower CamMC$_\Sigma$ than UCPE on 203 of the 272 PanShot clips with a frozen backbone and on 179 with a fine-tuned one.
Fine-tuning the backbone as well makes both methods more accurate, and \ours keeps its lead.
Here, per-frame ray cameras raise AUC@5 further, most on PanShot, whose camera often moves fast within a latent (\cref{sec:analysis}).

\begin{figure}[!t]
\centering
\includegraphics[width=\linewidth]{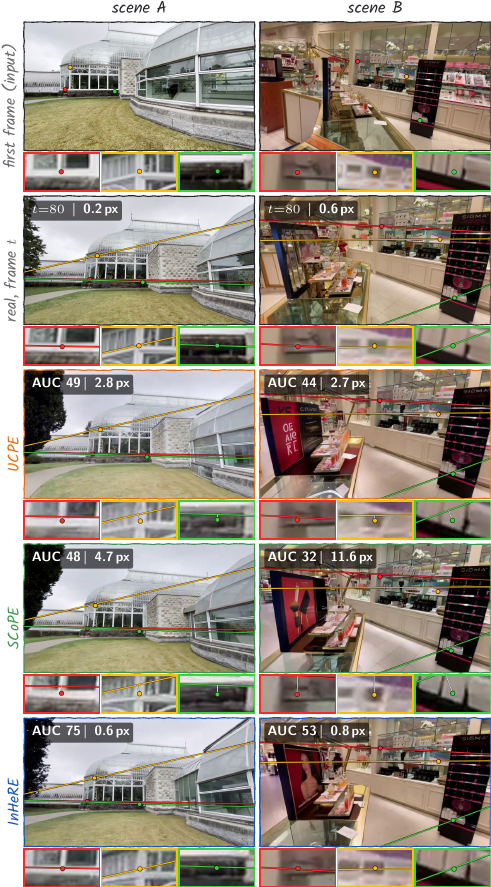}
\caption{\textbf{Reaching the requested camera} (Cosmos3-Nano, DL3DV). Three spread-out first-frame keypoints matched in frame $t$ of each video, with the epipolar lines of the requested camera motion (zooms below, offset to the line in white). In the recorded video, the matches lie on their lines. Tags: AUC@5 of the path and median distance of all matched keypoints to their lines.}
\label{fig:qualitative}
\crvspace{-20pt}
\end{figure}

\subsection{Multi-image-to-video}
\label{sec:i2v}

Neither of these tasks conditions the generation on more than one image.
We test this task with the open-weight Cosmos3-Nano world model~\cite{nvidia2026cosmos3} (32 heads of dimension 128 per layer), fine-tuned on DL3DV~\cite{ling2024dl3dv}.

\myparagraph{Base model.}
All arms start from the same model and share two extensions of Cosmos3-Nano.
First, posed images condition the generation.
Each is encoded on its own into a one-frame latent that is placed before the video with its own camera, kept noise-free and excluded from the loss, like the clean first frame of the video (details \insupp{sec:supp_cosmos}).
Second, as the DL3DV poses are metric, the trajectory is divided by its path length $s$, and $\log s$ in metres enters every block through a sinusoidal embedding, a small MLP and zero-initialized offsets of the block's modulation, so that the metric scale can be specified independently of the shape of the trajectory (\eg, ``move by 1\,m'').

\myparagraph{Compared methods.}
The arms differ only in how the camera enters: through the camera values of \ours in 8 heads (two key--value groups, with one ray camera per token, or per source frame in the per-frame variant), UCPE's camera-attention branch (without Pl\"ucker rays), SCoPE's rays, ReRoPE's projective camera blocks in the rotary channels, or absolute Pl\"ucker rays modulating every block (scale and shift), which adds $\log s$ linearly to its Pl\"ucker features.

\myparagraph{Protocol.}
All arms are fine-tuned together with the generator for 5k iterations at batch size 64, with the same data and schedule.
85\% of the training samples carry one to ten posed images, the first frame of the clip, other frames of the capture, or both, and the others only the caption and the trajectory (camera-controlled text-to-video).
We withhold $\log s$ for 20\% of the samples, as two or more posed images already show how far the camera moves relative to the scene.
We test on 134 DL3DV scenes, generating the recorded 8-second camera path of each (121 frames) from its caption and either its first frame (image-to-video), its frames at 0, 4 and 8\,s (three images on the trajectory), or three posed frames of the same capture taken outside the clip (three images off the trajectory).
We report the pose AUC@5 and AUC@30 and the position AUC@5\% and @10\% against the requested path, with poses estimated from the generated frames by \mbox{VGGT-$\Omega$}~\cite{wang2026vggtomega} (rotation and translation errors \insupp{tab:supp_cosmos_err}), LPIPS and FID against the recorded videos, and, to measure how much of the base model is kept, the FID of text-to-video samples without camera input, all averaged over 5 sampling seeds.

\begin{figure}[t]
\centering
\includegraphics[width=\linewidth]{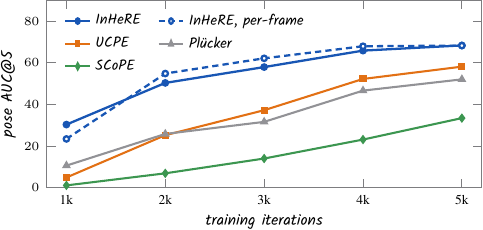}
\caption{\textbf{Adaptation} (Cosmos3-Nano). Pose AUC@5 on 64 DL3DV validation clips (off-trajectory task) during the fine-tuning of \cref{tab:i2v}.}
\label{fig:adapt}
\end{figure}

\myparagraph{Results.}
\ours is better than every baseline on every metric of \cref{tab:i2v}, in all four tasks.
In the image-to-video and off-trajectory tasks, its AUC@5 is about 15\% higher than UCPE's, a third higher than with Pl\"ucker modulation and about 1.8 times SCoPE's, and its position AUC exceeds UCPE's by 7 to 10 points.
ReRoPE is the least accurate arm in every pose and position AUC.
It also has the lowest FID of all arms in every task, and per-frame ray cameras add up to 1.3 points of AUC@5.
In \cref{fig:qualitative}, first-frame keypoints matched in later frames lie on the epipolar lines of the requested camera motion whatever their depth if the camera follows the request, while unmatched (\eg, hallucinated) content plays no role.
Over the 110 test scenes with matches in every video, the median match-to-line distance at $t{=}80$ is 0.8 pixels for \ours, 1.6 for UCPE, 5.0 for SCoPE, 1.9 for Pl\"ucker modulation and 0.3 for the recorded videos.
Because its camera values are read along the correspondences of the pretrained heads from the first update, \ours also adapts faster.
After 1k iterations, its AUC@5 is more than twice that of every baseline, and it matches the final accuracy of UCPE after 3k of the 5k iterations (\cref{fig:adapt}).

\subsection{Ablations}
\label{sec:analysis}

\myparagraph{Placement.}
\Cref{tab:placement} moves the same ray cameras from a parallel attention branch into value channels of the pretrained heads and changes nothing else.
In the heads, UCPE's own encoding raises AUC@5 by more than a third on RealEstate10K and by more than a quarter on PanShot with half the camera parameters, and on Cosmos3-Nano by about 10 points with a third of the camera parameters.
It also raises the position AUC in every case, so the gain is not limited to the directions of motion that the pose AUC measures.
The ray frame matters little, since \ours is about as accurate with UCPE's ray frames as with smallest-rotation frames (\suppref{sec:supp_scope}).

\myparagraph{Per-frame ray cameras.}
One ray camera per source frame helps where the camera moves within a latent.
In image-to-video it lowers AUC@5 on RealEstate10K and PanShot (\cref{tab:scope}), but it raises the frozen model's PanShot AUC@5 in text-to-video by 3.5 points (\cref{tab:ucpe}), and AUC@5 in all camera tasks of Cosmos3-Nano (\cref{tab:i2v}).
There, videos follow the camera motion within each latent.
Per-frame cameras gain 0.38 [0.33, 0.43] more AUC@5 against the requested trajectories than against ones with interpolated inner frames (\suppref{sec:supp_cosmos}).

\begin{table*}[t]
\centering
\caption{\textbf{Cosmos3-Nano} on DL3DV (134 test scenes, mean of 5 sampling seeds). Generation from the first frame (I2V), from three posed images off or on the requested trajectory, and text-to-video without camera input (T2V). Pose AUC and position AUC (Pos.\ AUC, at 5\% and 10\% of the path length) from VGGT-$\Omega$ poses, and LPIPS and FID against the recorded videos. Params: camera parameters. Pl\"ucker: per-token scale and shift in every block (includes CameraCtrl's additive injection), whose parameters are this per-block modulation, used by the other arms only for the trajectory scale. Bold: best. Shading, paired $t$-test over the sampling seeds: \gsw{30}~not significantly worse than the best ($p\geq0.05$), \gsw{20}~$p<0.05$, \gsw{10}~$p<0.01$, \gsw{0}~$p<0.001$.}
\label{tab:i2v}
\setlength{\tabcolsep}{3pt}
\resizebox{\textwidth}{!}{%
\begin{tabular}{lccccccccccccccccccc}
\toprule
& \multicolumn{5}{c}{I2V} & \multicolumn{6}{c}{Posed images, off-trajectory} & \multicolumn{6}{c}{Posed images, on-trajectory} & T2V & \\
\cmidrule(lr){2-6}\cmidrule(lr){7-12}\cmidrule(lr){13-18}\cmidrule(lr){19-19}
& \multicolumn{2}{c}{AUC$\uparrow$} & \multicolumn{2}{c}{Pos.\ AUC$\uparrow$} & & \multicolumn{2}{c}{AUC$\uparrow$} & \multicolumn{2}{c}{Pos.\ AUC$\uparrow$} & & & \multicolumn{2}{c}{AUC$\uparrow$} & \multicolumn{2}{c}{Pos.\ AUC$\uparrow$} & & & & \\
\cmidrule(lr){2-3}\cmidrule(lr){4-5}\cmidrule(lr){7-8}\cmidrule(lr){9-10}\cmidrule(lr){13-14}\cmidrule(lr){15-16}
Method & @5$^\circ$ & @30$^\circ$ & @5\% & @10\% & FID$\downarrow$ & @5$^\circ$ & @30$^\circ$ & @5\% & @10\% & LPIPS$\downarrow$ & FID$\downarrow$ & @5$^\circ$ & @30$^\circ$ & @5\% & @10\% & LPIPS$\downarrow$ & FID$\downarrow$ & FID$\downarrow$ & Params \\
\midrule
Pl\"ucker modulation & 49.3 & 89.3 & 67.5 & 83.2 & \cellcolor{gapgreen!30}15.8 & 51.3 & 89.7 & 66.6 & 82.9 & 0.318 & 17.5 & 61.7 & 91.7 & 79.0 & 89.3 & 0.134 & \cellcolor{gapgreen!10}4.7 & 80.4 & 151M \\
UCPE~\cite{zhang2026ucpe} & 56.9 & 90.6 & 72.1 & 85.8 & \cellcolor{gapgreen!30}15.5 & 57.9 & 91.0 & 71.4 & 85.6 & 0.297 & 17.3 & 64.6 & 92.2 & 80.7 & 90.1 & 0.129 & 4.8 & \cellcolor{gapgreen!10}81.0 & 604M \\
SCoPE~\cite{yin2026scope} & 36.1 & 85.6 & 55.2 & 75.8 & \cellcolor{gapgreen!30}15.7 & 36.5 & 85.5 & 52.4 & 74.6 & 0.373 & 18.3 & 52.6 & 89.3 & 72.9 & 86.3 & 0.167 & 5.0 & 77.8 & 24M \\
ReRoPE~\cite{li2026rerope} & 26.9 & 81.5 & 44.5 & 68.5 & \cellcolor{gapgreen!10}16.3 & 28.1 & 82.0 & 43.4 & 68.4 & 0.410 & 19.9 & 41.8 & 85.8 & 62.1 & 80.6 & 0.199 & 5.9 & 93.2 & 0 \\
\ours & \cellcolor{gapgreen!20}65.0 & \cellcolor{gapgreen!30}92.2 & \cellcolor{gapgreen!30}79.4 & \cellcolor{gapgreen!30}89.3 & \cellcolor{gapgreen!30}\textbf{15.3} & \cellcolor{gapgreen!30}67.7 & \cellcolor{gapgreen!30}93.0 & \cellcolor{gapgreen!30}81.8 & \cellcolor{gapgreen!30}\textbf{90.9} & \cellcolor{gapgreen!30}0.250 & \cellcolor{gapgreen!30}\textbf{15.9} & \cellcolor{gapgreen!10}69.1 & \cellcolor{gapgreen!10}93.3 & \cellcolor{gapgreen!30}\textbf{83.7} & \cellcolor{gapgreen!30}\textbf{91.6} & 0.108 & \cellcolor{gapgreen!30}\textbf{4.5} & \cellcolor{gapgreen!30}\textbf{73.4} & 94M \\
\ours, per-frame cameras & \cellcolor{gapgreen!30}\textbf{66.3} & \cellcolor{gapgreen!30}\textbf{92.5} & \cellcolor{gapgreen!30}\textbf{80.3} & \cellcolor{gapgreen!30}\textbf{89.9} & \cellcolor{gapgreen!30}15.6 & \cellcolor{gapgreen!30}\textbf{68.1} & \cellcolor{gapgreen!30}\textbf{93.1} & \cellcolor{gapgreen!30}\textbf{82.0} & \cellcolor{gapgreen!30}\textbf{90.9} & \cellcolor{gapgreen!30}\textbf{0.249} & \cellcolor{gapgreen!30}16.1 & \cellcolor{gapgreen!30}\textbf{69.7} & \cellcolor{gapgreen!30}\textbf{93.4} & \cellcolor{gapgreen!30}\textbf{83.7} & \cellcolor{gapgreen!30}\textbf{91.6} & \cellcolor{gapgreen!30}\textbf{0.106} & \cellcolor{gapgreen!20}4.6 & \cellcolor{gapgreen!20}76.7 & 94M \\
\bottomrule
\end{tabular}}
\crvspace{-0.6em}
\end{table*}

\begin{figure*}[t]
\centering
\includegraphics[width=\linewidth]{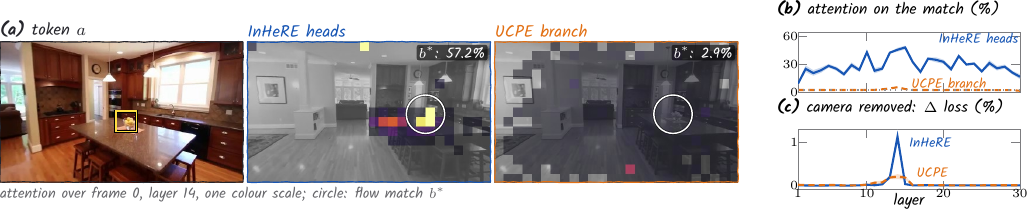}
\caption{\textbf{Where the camera is read} (models of \cref{tab:scope}, $\sigma=0.85$). (a)~Attention that carries the camera to a token $a$ of frame 40, over frame 0 at layer 14. The camera heads of \ours concentrate on the optical-flow match $b^*$ of $a$ (tag: share on its $3\times3$ tokens), while UCPE's branch spreads over the frame. (b)~Share of that attention on the correspondence per layer (24 RealEstate10K clips, 95\% intervals, chance 2.3\%). (c)~Loss increase when the camera is removed in a single layer.}
\label{fig:analysis}
\crvspace{-1.6em}
\end{figure*}

\begin{table}[b]
\crvspace{-0.8em}
\centering
\caption{\textbf{Placement.} The same ray cameras in a parallel attention branch / as camera values in the pretrained heads, all else unchanged (UCPE's ray cameras with the 5B image-to-video backbone, with 141.7M / 70.8M camera parameters, and per-frame ray cameras in Cosmos3-Nano, with 604M / 189M). The position AUC also counts how far the camera moves.}
\label{tab:placement}
\small
\setlength{\tabcolsep}{3.5pt}
\resizebox{\columnwidth}{!}{%
\begin{tabular}{lcccc}
\toprule
& \multicolumn{2}{c}{5B image-to-video} & \multicolumn{2}{c}{Cosmos3-Nano} \\
\cmidrule(lr){2-3}\cmidrule(lr){4-5}
Metric$\uparrow$ & RE10K & PanShot & I2V & Off-traj. \\
\midrule
AUC@5$^\circ$ & 28.7 / \textbf{39.1} & 17.5 / \textbf{22.4} & 57.2 / \textbf{67.6} & 58.4 / \textbf{68.3} \\
AUC@30$^\circ$ & 81.1 / \textbf{85.3} & 59.5 / \textbf{64.0} & 90.8 / \textbf{93.0} & 91.2 / \textbf{93.0} \\
Pos.\ AUC@5\% & 44.1 / \textbf{52.7} & 28.9 / \textbf{35.4} & 71.9 / \textbf{80.6} & 72.4 / \textbf{81.7} \\
Pos.\ AUC@10\% & 65.6 / \textbf{72.2} & 49.0 / \textbf{54.9} & 85.7 / \textbf{90.2} & 86.2 / \textbf{90.6} \\
\bottomrule
\end{tabular}}
\crvspace{-1.4em}
\end{table}

\myparagraph{Reading the camera values.}
\Cref{fig:analysis} shows where the trained models of \cref{tab:scope} read the camera.
The camera heads of \ours read it with pretrained attention that concentrates on the true correspondence of each token, up to 48\% at layer 15 against 2.3\% by chance, whereas UCPE's camera branch, which learns its own attention, stays at chance in every layer (\cref{fig:analysis}a,b).
The reason is intuitive.
To generate a consistent video, the pretrained model copies the appearance of each surface from the other frames where it is visible, so its heads already attend to the tokens that show the same surface, and \ours leaves this attention untouched.
UCPE's branch must instead learn new queries and keys from scratch, and within fine-tuning its attention stays close to uniform.
Removing the camera from a single layer matters almost only at layer 14, where the heads of \ours match well.
At $\sigma=0.85$, this layer alone accounts for 71\% of the loss increase caused by removing the camera from all layers, whereas UCPE's smaller effect is spread over layers 11--15 (\cref{fig:analysis}c).
Averaged over five noise levels, removing the camera values of \ours from all layers raises the loss by 2.7\%, against 1.5\% for UCPE's branch and 0.8\% for SCoPE's rays, and reading them with uniform weights is even worse than removing them, whereas UCPE's branch keeps a quarter of its benefit when made uniform.
The camera that finally reaches a token also comes from its correspondence, whereas in UCPE it is spread over the frame (\suppref{sec:supp_mechanism}).

\myparagraph{Camera logits.}
Giving the camera heads camera query and key channels too, as in GTA and UCPE and with a zero-initialized query gain, does not consistently improve accuracy.
In image-to-video (\cref{tab:scope}), it changes AUC@5 by $-3$ to $+2$ points across three in-head ray-camera variants (\suppref{tab:supp_logits}), with twice the camera parameters, and camera logits remain $3\cdot10^{-4}$ of the content logits.
On Cosmos3-Nano, the per-frame variant with camera logits matches the one without on every task and only adapts faster in the first 1k iterations (\suppref{tab:supp_logits}).
\ours therefore uses values only, which also keeps the camera out of every attention logit, including those of video-to-text attention in backbones that share one softmax.

\section{Conclusion}
\label{sec:conclusion}

When camera control is added to a pretrained model, where a camera encoding acts matters as much as what it encodes.
A relative camera encoding in a parallel branch must learn its own attention from scratch.
Placed in the values of the pretrained heads, the same geometry is read along the correspondences these heads already find.
\ours realizes this with zero-initialized in-head camera values, exact equivalence to the pretrained model at initialization, no camera in the attention logits and invariance to the world frame.
In image-to-video, it triples SCoPE's pose AUC@5 and places the camera more accurately than SCoPE and UCPE, at equal video quality.
In text-to-video, it is more accurate than UCPE with half the parameters of its adapter, with a frozen or a fine-tuned backbone.
In multi-image-to-video, it is more accurate than every alternative and matches UCPE's final accuracy after 60\% of training.

\myparagraph{Limitations.}
\ours reuses the attention of a pretrained model, so it targets fine-tuning rather than training from scratch.
The widened heads need kernels with head dimension $d+d_c$ and an explicit softmax scale (FlashAttention-2, PyTorch).
A training step takes 3\% longer than UCPE's, and, like UCPE, \ours needs a known camera model.

\appendix
\setcounter{dbltopnumber}{3}\renewcommand{\dbltopfraction}{0.9}\renewcommand{\dblfloatpagefraction}{0.8}
\setcounter{topnumber}{3}\renewcommand{\topfraction}{0.9}\renewcommand{\textfraction}{0.07}
\section*{Appendix}

\begin{suppintro}
This appendix gives the details needed to reproduce our experiments and further evidence for our claims.
We detail the implementation, training and evaluation of the three tasks (\cref{sec:supp_impl,sec:supp_cosmos,sec:supp_scope}) and the metrics (\cref{sec:supp_metrics}), and complete the main results with further thresholds, confidence intervals, per-clip comparisons, standard deviations over sampling seeds and further metrics (\cref{sec:supp_metrics,sec:supp_native,sec:supp_cosmos}).
We present further qualitative results (\cref{sec:supp_ucpe,sec:supp_cosmos,sec:supp_scope}), show that the heads of the pretrained backbone already attend along cross-frame correspondences and detail how the camera reaches each token (\cref{sec:supp_mechanism}), and discuss further related work (\cref{sec:supp_related}).
We also detail how we trained ReRoPE (\cref{sec:supp_rerope}).
\end{suppintro}

\section{Implementation details}
\label{sec:supp_impl}

We detail the camera channels and ray cameras of \ours and the training and evaluation settings shared by all methods.

\myparagraph{Resolution.}
Image-to-video and text-to-video train and evaluate at $480\times832$ pixels with 81 frames (16 fps).
Multi-image-to-video trains and generates at $480\times832$ with 121 frames (15 fps).
At this width, the 16:9 frames of DL3DV fill the top 468 rows, and Cosmos3-Nano pads the remaining rows.
All its metrics therefore use the top $464\times832$ pixels of the generated and recorded frames, the 29 rows of 16-pixel autoencoder patches that contain no padding, so that padding enters no metric.

\myparagraph{Camera channels.}
Each camera head projects the attention input with a bias-free linear layer to $d_c=64$ value channels.
In the widened attention call (\cref{sec:inhead}), the key channels next to the zero query channels are zero as well.
Like pixels without a valid ray (\cref{sec:perray}), tokens without a camera, such as the caption tokens of Cosmos3-Nano, carry $\D\coloneqq\mathbf{0}$ and $\D^{-1}\coloneqq\mathbf{0}$, so they neither deliver nor receive camera values.
For the camera-logit ablation (\cref{sec:analysis}), camera queries and keys are projected likewise and RMS-normalized per head, with the query gain initialized at zero and the key gain at one.
The projections are initialized from a normal distribution with standard deviation $C^{-1/2}$, where $C$ is the token width (\cref{sec:prelim}), truncated at three standard deviations, and the output projection at zero.
With the output projection at zero, the value projections receive non-zero gradients from the second update on.
The camera transforms are applied in float32, and attention runs in bf16.
In text-to-video, the nine heads without camera channels keep the backbone's attention call, and UCPE's adapter uses the same attention kernel as the camera heads of \ours.

\myparagraph{Inference cost.}
An optimized implementation of the camera values adds 2 to 6\% to the generation time of a video on one H100 GPU, against the same backbone without camera module (36.4 vs.\ 35.7\,s in image-to-video, 103.0 vs.\ 96.8\,s in text-to-video, 51.8 vs.\ 50.1\,s in multi-image-to-video).
It fuses the camera value projection into the value projection and the camera output projection into the output projection, applies each camera transform in one kernel, and lets the camera heads attend with their pretrained 128-channel queries and keys and 192-channel values.
Per-frame ray cameras cost the same.
The remaining cost comes mostly from the wider values of the camera heads and is largest where attention dominates the computation, as in text-to-video with 33k tokens.

\myparagraph{Ray cameras.}
In text-to-video, patch-center rays are computed with UCPE's unprojection at the patch grid ($30\times52$ for $480\times832$ inputs), so both methods see the same ray directions.
The smallest rotations are computed in float64.
The ray cameras of a token are stored as $(\D,\D^{-1})$ pairs, \ie 32 values per camera (four cameras in the per-frame variant).
In the per-frame variant, each channel group is transformed by the ray cameras of its own source frame, so the world-frame invariance of \cref{sec:inhead} holds group by group.

\myparagraph{Training.}
\Cref{tab:supp_training} gives the optimization, hardware, pose estimation and sampling of each task.
The 10k iterations of image-to-video and text-to-video (\cref{sec:experiments}) are those of SCoPE's released configuration~\cite{yin2026scope} and of UCPE's training schedule~\cite{zhang2026ucpe}, whereas multi-image-to-video trains for 5k iterations because each iteration has eight times as many clips, so its models still see four times as many training clips.
In text-to-video, UCPE and \ours are trained and sampled with the commands and settings of UCPE's official repository, so only the camera condition differs.

\begin{table*}[t]
\centering
\caption{\textbf{Training and evaluation of each task}, complementing the protocols of \cref{sec:experiments}. The 5B and 1.3B backbones are those of SCoPE's ablations~\cite{yin2026scope} and of UCPE~\cite{zhang2026ucpe}. Training times on H100 GPUs, without evaluation.}
\label{tab:supp_training}
\small
\begin{tabular}{>{\raggedright\arraybackslash}p{2.4cm}>{\raggedright\arraybackslash}p{4.4cm}>{\raggedright\arraybackslash}p{4.4cm}>{\raggedright\arraybackslash}p{4.4cm}}
\toprule
& Image-to-video (\cref{tab:scope}) & Text-to-video (\cref{tab:ucpe}) & Multi-image-to-video (\cref{tab:i2v}) \\
\midrule
Optimizer & AdamW, learning rate $2\cdot10^{-5}$, cosine decay to 10\%, gradient clipping 1.0 & AdamW, learning rate $10^{-4}$. With the fine-tuned backbone, $2\cdot10^{-5}$ for the backbone, cosine decay to 10\% and gradient clipping 1.0 & AdamW, learning rate $3.5\cdot10^{-5}$ ($5\times$ for the camera modules), 200 warmup iterations and linear decay \\
GPUs, training time & 8, about 31\,h & 8, about 14\,h (15\,h with the fine-tuned backbone) & 32, about 14\,h \\
Pose estimator & ViPE~\cite{huang2025vipe} & ViPE~\cite{huang2025vipe} & \mbox{VGGT-$\Omega$}~\cite{wang2026vggtomega} \\
Sampling & 50 steps, classifier-free guidance 5, timestep shift 5 & 50 steps, classifier-free guidance 5 & UniPC, 35 steps, classifier-free guidance 6 on the caption, timestep shift 10 \\
\bottomrule
\end{tabular}
\end{table*}

\myparagraph{Evaluation.}
In text-to-video, we run UCPE's evaluation script with operational changes only (file paths, disabled visualizations and parallel execution on several GPUs).
The pose AUC and the position AUC (\cref{sec:supp_metrics}) are computed from the same ViPE trajectories, on all 81 frames, against the target trajectories of the 272 PanShot test clips that pass UCPE's jitter filter and of the 100 RealEstate10K trajectories.
UCPE's own metrics (\cref{sec:supp_native}) divide the translations of each trajectory by their largest norm, and on RealEstate10K UCPE's evaluation script takes 16 frames at stride 4, which is why the $\Sigma$ errors of \cref{tab:ucpe} end at frame 60.

\myparagraph{PanShot.}
The 272 PanShot test clips of text-to-video comprise 69 pinhole clips and 203 clips with the unified camera model (distortion parameter $\xi$ up to 2.3), with horizontal fields of view from 90$^\circ$ to 200$^\circ$ (above 120$^\circ$ for 178 clips and above 180$^\circ$ for 29).
Before ViPE estimates the poses, UCPE's evaluation rectifies every generated and recorded video to a pinhole camera with a horizontal field of view of at most 100$^\circ$, using the lens of the clip.
In image-to-video, PanShot contributes its 89 pinhole test clips (\cref{sec:supp_scope}).

\section{Metrics}
\label{sec:supp_metrics}

We define the pose AUC and the position AUC reported in all tasks and the $\Sigma$ errors of UCPE.
We also report the AUC at further thresholds and give confidence intervals and per-clip comparisons.

\myparagraph{Definitions.}
Let $\mathbf{P}_t$ and $\hat{\mathbf{P}}_t$, $t=1,\dots,T$, be the requested and the estimated camera-to-world poses.
For UCPE's errors RotErr$_\Sigma$, TransErr$_\Sigma$ and CamMC$_\Sigma$, both trajectories are expressed relative to their first frame and their translations are divided by their largest norm over the clip.
RotErr$_\Sigma$ is the sum over frames of the angle of $\mathbf{R}_t^\top\hat{\mathbf{R}}_t$, TransErr$_\Sigma$ the sum of $\|\mathbf{t}_t-\hat{\mathbf{t}}_t\|$, and CamMC$_\Sigma$ the sum of the Frobenius norm of $[\mathbf{R}_t\,|\,\mathbf{t}_t]-[\hat{\mathbf{R}}_t\,|\,\hat{\mathbf{t}}_t]$, so their values depend on the clip length (\cref{sec:supp_native}).
For the AUC we follow the structure-from-motion benchmark of GLOMAP~\cite{pan2024glomap}.
For every ordered pair of frames $(i,j)$, the error is the larger of the angle of the residual relative rotation and the angle between the requested and the estimated relative translation directions.
The AUC at threshold $\tau$ is the area under the recall curve of these errors between 0 and $\tau$, divided by $\tau$, computed per source frame and averaged over frames.
The position AUC follows GLOMAP's evaluation of sequential data.
With camera centers $\mathbf{c}_t$ and $\hat{\mathbf{c}}_t$ expressed relative to the first camera, which the two trajectories share, the estimated path is scaled by the robust fit $s^*\coloneqq\arg\min_s\sum_t\|s\hat{\mathbf{c}}_t-\mathbf{c}_t\|$, the error of frame $t>1$ is $\|s^*\hat{\mathbf{c}}_t-\mathbf{c}_t\|/L$, with $L$ the length of the requested path, and PosAUC@$\tau$ is the area under the recall curve of these errors between 0 and $\tau$, divided by $\tau$.
Thresholds are relative to $L$ because the requested trajectories have no metric scale.
The same definitions are used in multi-image-to-video.
There, LPIPS against the recorded video is reported only for generation from posed images, which show the scene of the recorded video, because from the first frame alone the model has to invent the regions that come into view, and these need not match the recording.
All metrics are averaged over the test clips, and in multi-image-to-video also over 5 sampling seeds (\cref{tab:i2v}).
Their confidence intervals and significance tests are given below.

\myparagraph{AUC thresholds.}
\Cref{tab:supp_auc} reports the AUC from 1$^\circ$ to 30$^\circ$.
At 1$^\circ$, all generated videos score below 3 while the pose estimator reaches 18--29 on the real videos, so the smallest thresholds mostly measure the estimator.
The differences between methods are largest at 3--10$^\circ$.

\begin{table}[h]
\centering
\caption{\textbf{Relative-pose AUC at several thresholds} in image-to-video (\cref{tab:scope}) and text-to-video (\cref{tab:ucpe}, frozen backbone). Gray: SCoPE's released 14B model and the pose estimator on the recorded videos. Shading, paired bootstrap over test clips in each block: \gsw{30}~not significantly worse than the best ($p\geq0.05$), \gsw{20}~$p<0.05$, \gsw{10}~$p<0.01$, \gsw{0}~$p<0.001$.}
\label{tab:supp_auc}
\resizebox{\linewidth}{!}{%
\begin{tabular}{lcccccc}
\toprule
Method & @1$\uparrow$ & @3$\uparrow$ & @5$\uparrow$ & @10$\uparrow$ & @20$\uparrow$ & @30$\uparrow$ \\
\midrule
\multicolumn{7}{l}{\emph{Image-to-video, RealEstate10K (500 clips)}} \\
UCPE & 1.3 & 13.7 & 28.7 & 53.2 & 73.0 & 81.1 \\
SCoPE & 0.3 & 4.6 & 12.7 & 34.1 & 59.0 & 70.7 \\
\ours & \cellcolor{gapgreen!30}\textbf{2.9} & \cellcolor{gapgreen!30}\textbf{21.3} & \cellcolor{gapgreen!30}\textbf{38.2} & \cellcolor{gapgreen!30}\textbf{61.8} & \cellcolor{gapgreen!30}\textbf{78.7} & \cellcolor{gapgreen!30}\textbf{85.2} \\
\gry{SCoPE 14B (released)} & \gry{0.6} & \gry{8.1} & \gry{19.5} & \gry{41.9} & \gry{63.7} & \gry{73.8} \\
\gry{Real test videos} & \gry{29.0} & \gry{59.8} & \gry{71.0} & \gry{81.9} & \gry{89.1} & \gry{92.0} \\
\midrule
\multicolumn{7}{l}{\emph{Image-to-video, PanShot (89 clips)}} \\
UCPE & \cellcolor{gapgreen!30}0.9 & \cellcolor{gapgreen!10}8.5 & 17.5 & 34.2 & \cellcolor{gapgreen!10}51.1 & \cellcolor{gapgreen!20}59.5 \\
SCoPE & 0.1 & 2.7 & 7.3 & 20.7 & 40.5 & 51.1 \\
\ours & \cellcolor{gapgreen!30}\textbf{1.4} & \cellcolor{gapgreen!30}\textbf{12.4} & \cellcolor{gapgreen!30}\textbf{23.4} & \cellcolor{gapgreen!30}\textbf{40.9} & \cellcolor{gapgreen!30}\textbf{56.1} & \cellcolor{gapgreen!30}\textbf{63.2} \\
\gry{SCoPE 14B (released)} & \gry{0.2} & \gry{3.3} & \gry{8.5} & \gry{21.8} & \gry{39.4} & \gry{49.5} \\
\gry{Real test videos} & \gry{18.5} & \gry{39.8} & \gry{49.4} & \gry{60.0} & \gry{68.5} & \gry{72.8} \\
\midrule
\multicolumn{7}{l}{\emph{Text-to-video, PanShot (272 clips)}} \\
UCPE & 0.3 & 4.2 & 10.6 & 27.2 & 47.4 & 57.8 \\
\ours & \cellcolor{gapgreen!30}\textbf{0.8} & \cellcolor{gapgreen!30}\textbf{6.9} & \cellcolor{gapgreen!30}\textbf{15.5} & \cellcolor{gapgreen!30}\textbf{33.4} & \cellcolor{gapgreen!30}\textbf{52.3} & \cellcolor{gapgreen!30}\textbf{61.6} \\
\gry{Real test videos} & \gry{20.6} & \gry{44.5} & \gry{54.8} & \gry{66.5} & \gry{75.8} & \gry{80.3} \\
\bottomrule
\end{tabular}}
\end{table}

\myparagraph{Confidence intervals and per-clip comparisons.}
\Cref{tab:supp_stats} reports the paired differences between \ours and UCPE, the strongest baseline, with 95\% bootstrap intervals over the test clips.
\ours has a significantly higher pose and position AUC in every task and at every threshold.
The only interval that reaches zero is AUC@30$^\circ$ on RealEstate10K with a fine-tuned backbone (100 clips).
In image-to-video, the intervals of the FVD differences contain zero on both test sets (RealEstate10K $-0.4$ [$-11.0$, $+4.8$], PanShot $+9.1$ [$-41.0$, $+68.5$], paired bootstrap over the per-video I3D features), so the video quality of the two methods is equal within the precision of the evaluation.

\myparagraph{Shading.}
The paired bootstrap of \cref{tab:scope,tab:ucpe} draws 200 resamples of the test clips, the same for all models and for the real videos.
FVD and FID are recomputed on every resample from per-video I3D features and per-frame Inception features, which reproduce the values of the tables.
The two-sided $p$-value follows from the bootstrap standard error of the difference.
Gray rows are not tested.
These tests measure the variability due to the test set and to sampling, not that due to training.
In multi-image-to-video (\cref{tab:i2v}), every model generates the 134 test scenes with 5 sampling seeds, and the tables report the mean and standard deviation over the seeds of the per-seed metrics.
Its shading is a paired $t$-test over the 5 seeds against the best model, so it measures the variability due to sampling on a fixed test set.
The tables of \thissupp{} that extend \cref{tab:scope,tab:ucpe,tab:i2v} are shaded with the same tests and tiers.

\begin{table*}[t]
\centering
\caption{\textbf{Paired comparison} of \ours with UCPE, the strongest baseline. Mean difference (\ours minus UCPE) over the test clips, with its 95\% bootstrap interval (clips resampled with replacement, 4{,}000 times). An interval that contains 0 means that the difference is within the noise of the test set.}
\label{tab:supp_stats}
\small
\begin{tabular}{lcccc}
\toprule
Setting (clips) & $\Delta$AUC@5$^\circ\uparrow$ & $\Delta$AUC@30$^\circ\uparrow$ & $\Delta$PosAUC@5\%$\uparrow$ & $\Delta$PosAUC@10\%$\uparrow$ \\
\midrule
\multicolumn{5}{l}{\emph{Image-to-video}} \\
RealEstate10K (500) & $+9.5$ {\scriptsize[$+7.8$, $+11.1$]} & $+4.1$ {\scriptsize[$+3.0$, $+5.3$]} & $+7.7$ {\scriptsize[$+5.9$, $+9.4$]} & $+6.0$ {\scriptsize[$+4.4$, $+7.6$]} \\
PanShot (89) & $+5.9$ {\scriptsize[$+2.7$, $+9.2$]} & $+3.7$ {\scriptsize[$+0.3$, $+7.6$]} & $+5.5$ {\scriptsize[$+1.7$, $+9.3$]} & $+5.6$ {\scriptsize[$+1.5$, $+9.5$]} \\
\midrule
\multicolumn{5}{l}{\emph{Text-to-video}} \\
PanShot (272) & $+4.9$ {\scriptsize[$+3.2$, $+6.5$]} & $+3.9$ {\scriptsize[$+2.1$, $+5.7$]} & $+6.6$ {\scriptsize[$+4.8$, $+8.3$]} & $+7.2$ {\scriptsize[$+5.2$, $+9.1$]} \\
RealEstate10K (100) & $+9.1$ {\scriptsize[$+5.9$, $+12.3$]} & $+6.2$ {\scriptsize[$+2.4$, $+9.7$]} & $+10.0$ {\scriptsize[$+7.0$, $+13.1$]} & $+11.3$ {\scriptsize[$+7.4$, $+15.0$]} \\
PanShot, fine-tuned (272) & $+6.9$ {\scriptsize[$+4.7$, $+9.0$]} & $+3.1$ {\scriptsize[$+1.2$, $+5.2$]} & $+8.7$ {\scriptsize[$+6.2$, $+11.0$]} & $+7.3$ {\scriptsize[$+4.9$, $+9.7$]} \\
RealEstate10K, fine-tuned (100) & $+5.5$ {\scriptsize[$+1.1$, $+10.1$]} & $+3.4$ {\scriptsize[$-0.0$, $+6.9$]} & $+8.1$ {\scriptsize[$+3.4$, $+12.8$]} & $+6.9$ {\scriptsize[$+2.5$, $+11.7$]} \\
\bottomrule
\end{tabular}
\end{table*}

\section{Full results in the original protocols}
\label{sec:supp_native}

This section compares the three backbones with and without camera module, completes the text-to-video results with the remaining Q-Align scores and the per-clip distribution of the $\Sigma$ errors, and checks our image-to-video run of SCoPE against its published results.

\myparagraph{Q-Align.}
\Cref{tab:supp_ucpe_re10k} completes the video quality (VQ) of \cref{tab:ucpe} with the image quality (IQ) and aesthetics (IA) scores of Q-Align on RealEstate10K.

\begin{table}[h]
\centering
\caption{\textbf{Q-Align image scores in text-to-video} (RealEstate10K, 100 test trajectories, frozen backbone, models of \cref{tab:ucpe}). $\dagger$: reported by UCPE~\cite{zhang2026ucpe}. Shading, paired bootstrap over test clips against the best of our trained models: \gsw{30}~not significantly worse ($p\geq0.05$), \gsw{20}~$p<0.05$, \gsw{10}~$p<0.01$, \gsw{0}~$p<0.001$. Gray: the frozen backbone without camera module. $\dagger$ and gray rows are not tested.}
\label{tab:supp_ucpe_re10k}
\small
\begin{tabular}{lcc}
\toprule
Method & IQ$\uparrow$ & IA$\uparrow$ \\
\midrule
CameraCtrl$^\dagger$~\cite{he2024cameractrl} & 0.688 & 0.331 \\
AC3D$^\dagger$~\cite{bahmani2024ac3d} & 0.770 & 0.365 \\
ReCamMaster$^\dagger$~\cite{bai2025recammaster} & 0.949 & 0.519 \\
CameraCtrl (DiT)$^\dagger$ & \textbf{0.982} & \textbf{0.569} \\
UCPE$^\dagger$~\cite{zhang2026ucpe} & 0.948 & 0.469 \\
\midrule
UCPE (retrained) & 0.945 & 0.450 \\
\ours & \cellcolor{gapgreen!30}0.960 & \cellcolor{gapgreen!30}0.471 \\
\ours, per-frame cameras & 0.951 & \cellcolor{gapgreen!10}0.456 \\
\gry{Without camera module} & \gry{0.981} & \gry{0.543} \\
\bottomrule
\end{tabular}
\end{table}

\myparagraph{Backbones without camera module.}
We evaluate each backbone without camera module with the same protocol.
In multi-image-to-video, text-to-video generation without camera input is the same task for every model and measures what the camera fine-tuning costs in quality.
Of all methods, \ours raises this FID the least (\cref{tab:supp_cosmos_err}).
In text-to-video with the frozen backbone, the backbone without camera module reaches a VQ of 0.988 on RealEstate10K, and \ours lowers the three Q-Align scores less than UCPE (\cref{tab:ucpe,tab:supp_ucpe_re10k}).
In image-to-video, the backbone without camera module reaches a CLIP-T of 24.37 on RealEstate10K and 25.83 on PanShot, slightly below \ours (\cref{tab:scope}).
Against the recorded videos, the backbones without camera module score far worse than every model with camera control (FVD 396.5 on RealEstate10K in image-to-video, FID 26.1 in multi-image-to-video), but these scores also measure whether the requested camera is followed, which a model without camera input does not do (AUC@5 0.5 in multi-image-to-video).

\myparagraph{Per-clip $\Sigma$ errors.}
\Cref{tab:supp_sigma} extends the per-clip analysis of \cref{sec:ucpe_setup} to all three $\Sigma$ errors and both backbones.
The 5\% worst clips carry 22 to 60\% of a model's summed errors, \ours has the lower error on most clips in every case (sign test, $p<10^{-5}$), and all median differences favor \ours.

\begin{table*}[t]
\centering
\caption{\textbf{Per-clip $\Sigma$ errors} in text-to-video (PanShot, 272 clips, models of \cref{tab:ucpe}). Share of the summed error carried by the 5\% worst clips, number of clips on which each method has the lower error (bold: the larger) with the $p$-value of a two-sided sign test, and median per-clip difference (UCPE minus \ours).}
\label{tab:supp_sigma}
\small
\begin{tabular}{llcccccc}
\toprule
& & \multicolumn{2}{c}{5\% worst clips} & \multicolumn{2}{c}{Lower error on} & & \\
\cmidrule(lr){3-4}\cmidrule(lr){5-6}
Backbone & Error & UCPE & \ours & UCPE & \ours & $p$ & Median diff. \\
\midrule
frozen & RotErr$_\Sigma$ & 29\% & 42\% & 61 & \textbf{211} & $2\cdot10^{-20}$ & $+0.80$ \\
frozen & TransErr$_\Sigma$ & 24\% & 27\% & 73 & \textbf{199} & $1\cdot10^{-14}$ & $+1.51$ \\
frozen & CamMC$_\Sigma$ & 22\% & 26\% & 69 & \textbf{203} & $2\cdot10^{-16}$ & $+2.17$ \\
\midrule
fine-tuned & RotErr$_\Sigma$ & 40\% & 60\% & 76 & \textbf{196} & $2\cdot10^{-13}$ & $+0.42$ \\
fine-tuned & TransErr$_\Sigma$ & 29\% & 31\% & 99 & \textbf{173} & $9\cdot10^{-6}$ & $+0.81$ \\
fine-tuned & CamMC$_\Sigma$ & 28\% & 34\% & 93 & \textbf{179} & $2\cdot10^{-7}$ & $+1.07$ \\
\bottomrule
\end{tabular}
\end{table*}

\myparagraph{Image-to-video.}
In SCoPE's own metric (CamMC between the ViPE trajectories of the generated and of the real videos, at ViPE's scale), our run of SCoPE reaches 0.729 on RealEstate10K, lower than the 5B result that SCoPE reports on its own test split (0.802, or 0.836 when trained on the same data as our runs), so the reproduction does not handicap the baseline.
Our run of UCPE reaches 0.575, against the 0.909 that SCoPE reports for it, so the order of the two methods differs from SCoPE's paper because UCPE is stronger in our runs, not because SCoPE is weaker.
SCoPE's released 14B model also trails our run of UCPE in pose AUC (\cref{tab:scope}).

\section{Qualitative results in text-to-video}
\label{sec:supp_ucpe}

\begin{figure*}[t]
\centering
\includegraphics[width=\linewidth]{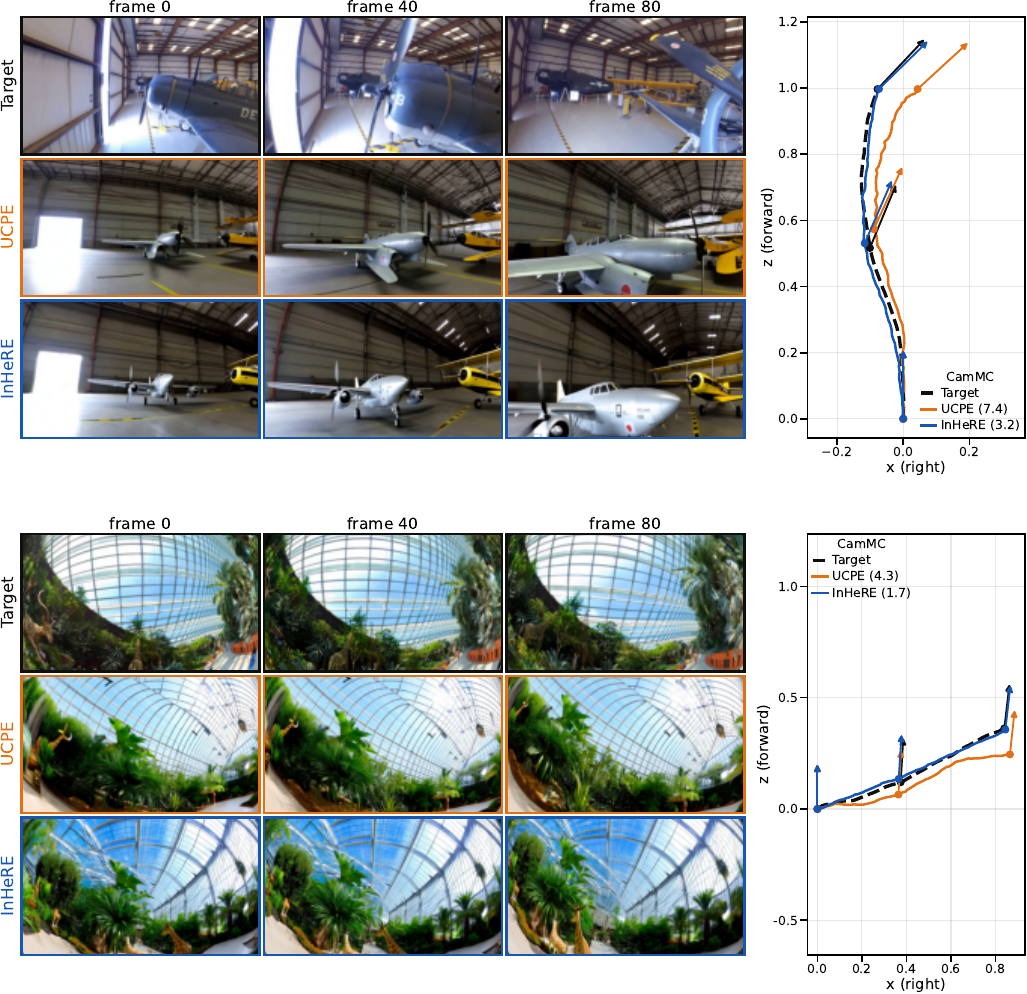}
\caption{\textbf{Qualitative comparison in text-to-video} (PanShot, frozen backbone, models of \cref{tab:ucpe}).
Target renders and videos generated by UCPE and \ours for two test clips.
Plots: top-down camera paths in the first camera's frame ($x$ right, $z$ forward, translations normalized as in UCPE's pose metric) of the target and of the generated videos as estimated by ViPE, with the viewing directions at the shown frames and the clip's CamMC$_\Sigma$ in the legend.
In the second half of both clips, UCPE drifts away from the target path, to the right on the top clip and with too little forward motion on the bottom clip, whereas \ours follows it. On both clips, \ours has the lower CamMC$_\Sigma$ in each of the two training runs of both methods.}
\label{fig:supp_qualitative_ucpe}
\end{figure*}

\Cref{fig:supp_qualitative_ucpe} shows two text-to-video test clips.

\section{Multi-image-to-video details}
\label{sec:supp_cosmos}

\myparagraph{Multi-image conditioning.}
Cosmos3-Nano processes a packed sequence of caption and vision tokens with joint self-attention.
Each posed image (\cref{sec:i2v}) is a separate vision item of 390 tokens at 480p, placed after the caption and before the 31 latent frames of the video, and receives no timestep embedding.
All vision items restart the 3D rotary positions at the same origin, so a conditioning image shares the positions of the first video frame and carries no temporal position.
Conditioning images are therefore told apart only by their content and camera.
Their poses are expressed in the frame of the first video camera and divided by the path length $s$ of the trajectory, and they enter the camera pathway of each arm like the video's.
For \ours, each token of a conditioning image carries the ray camera of that image, repeated in all four source-frame slots in the per-frame variant, like the tokens of the first latent.
The scale features are given to video tokens only.
Vision tokens attend to the caption and to all vision tokens of their sample in every layer, without masking between conditioning images.
In training, the number of conditioning images is drawn per sample (none in 30\% of the samples, otherwise from 1 to 9, mean 3.25, anywhere in the capture), and the first frame is given in half of the samples without and a seventh of the samples with other images.

\myparagraph{Camera modules.}
Cosmos3-Nano has 36 layers of width 4096 with grouped key--value heads.
Each of the two key--value heads of the camera heads of \ours (\cref{sec:i2v}) computes one set of camera values per key token $b$, transformed by $\D_b^{-1}$, the inverse of the ray camera of $b$, and each of the four query heads of its group reads them with its own attention weights and transforms the result by the ray camera $\D_a$ of the query token $a$ before the zero-initialized output projection.
UCPE's camera-attention branch has its own query, key, value and output projections for 8 heads of dimension 128 in every layer, as many heads as the camera heads of \ours.
In the Pl\"ucker arm, a 6.4K-parameter layer encodes the rays for the per-block modulation.

\begin{figure*}[h]
\centering
\includegraphics[width=\linewidth]{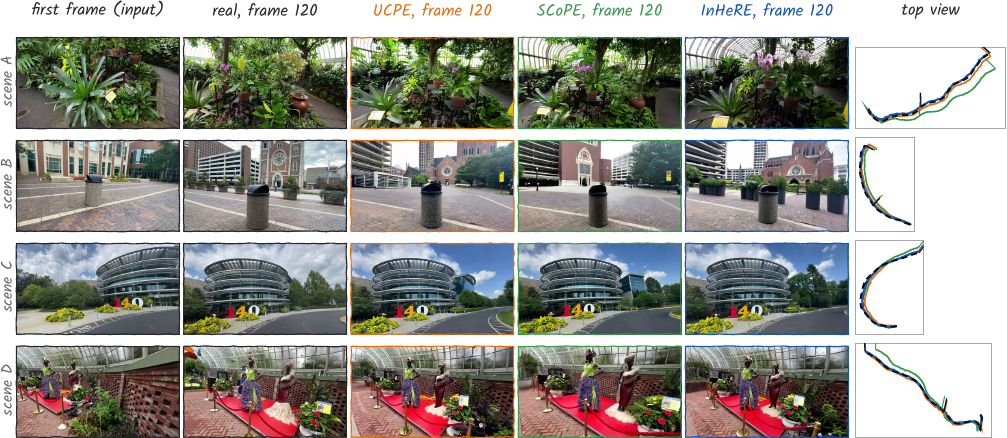}
\caption{\textbf{Curved camera paths in multi-image-to-video} (DL3DV, from the first frame). First frame, frame 120 of the recorded video and of each method, and top views of the camera paths estimated by \mbox{VGGT-$\Omega$}, each scaled to the requested path (dashed) by one scale fit as in the metric. AUC@5 of \ours / UCPE / SCoPE: A 66.5 / 35.5 / 8.2, B 72.9 / 42.1 / 40.4 (a 119$^\circ$ turn), C 60.6 / 37.2 / 29.9, D 71.6 / 50.4 / 17.3. Over the third of the test scenes with the most curved paths, the mean AUC@5 is 64.7 for \ours, 56.2 for UCPE, 34.0 for SCoPE and 42.9 for Pl\"ucker modulation, against 65.1, 57.5, 37.1 and 49.3 over all scenes, so \ours keeps its accuracy on curved paths while the baselines lose 1 to 6 points.}
\label{fig:supp_cosmos_qual}
\end{figure*}

\begin{table*}[t]
\centering
\caption{\textbf{Multi-image-to-video, pose and position AUC} (\cref{tab:i2v}). Mean $\pm$ std over 5 sampling seeds, DL3DV, 134 test scenes. Shading, paired $t$-test over the sampling seeds: \gsw{30}~not significantly worse than the best ($p\geq0.05$), \gsw{20}~$p<0.05$, \gsw{10}~$p<0.01$, \gsw{0}~$p<0.001$.}
\label{tab:supp_cosmos_all}
\setlength{\tabcolsep}{3pt}
\resizebox{\textwidth}{!}{%
\begin{tabular}{lcccccccccccc}
\toprule
& \multicolumn{4}{c}{I2V} & \multicolumn{4}{c}{Posed images, off-trajectory} & \multicolumn{4}{c}{Posed images, on-trajectory} \\
\cmidrule(lr){2-5}\cmidrule(lr){6-9}\cmidrule(lr){10-13}
& \multicolumn{2}{c}{Pose AUC$\uparrow$} & \multicolumn{2}{c}{Pos.\ AUC$\uparrow$} & \multicolumn{2}{c}{Pose AUC$\uparrow$} & \multicolumn{2}{c}{Pos.\ AUC$\uparrow$} & \multicolumn{2}{c}{Pose AUC$\uparrow$} & \multicolumn{2}{c}{Pos.\ AUC$\uparrow$} \\
\cmidrule(lr){2-3}\cmidrule(lr){4-5}\cmidrule(lr){6-7}\cmidrule(lr){8-9}\cmidrule(lr){10-11}\cmidrule(lr){12-13}
Method & @5$^\circ$ & @30$^\circ$ & @5\% & @10\% & @5$^\circ$ & @30$^\circ$ & @5\% & @10\% & @5$^\circ$ & @30$^\circ$ & @5\% & @10\% \\
\midrule
Pl\"ucker modulation & 49.3\,{\tiny$\pm$1.1} & 89.3\,{\tiny$\pm$.2} & 67.5\,{\tiny$\pm$1.1} & 83.2\,{\tiny$\pm$.5} & 51.3\,{\tiny$\pm$.9} & 89.7\,{\tiny$\pm$.2} & 66.6\,{\tiny$\pm$.9} & 82.9\,{\tiny$\pm$.4} & 61.7\,{\tiny$\pm$.4} & 91.7\,{\tiny$\pm$.1} & 79.0\,{\tiny$\pm$.5} & 89.3\,{\tiny$\pm$.3} \\
UCPE~\cite{zhang2026ucpe} & 56.9\,{\tiny$\pm$1.1} & 90.6\,{\tiny$\pm$.3} & 72.1\,{\tiny$\pm$1.2} & 85.8\,{\tiny$\pm$.7} & 57.9\,{\tiny$\pm$.9} & 91.0\,{\tiny$\pm$.3} & 71.4\,{\tiny$\pm$1.2} & 85.6\,{\tiny$\pm$.7} & 64.6\,{\tiny$\pm$.2} & 92.2\,{\tiny$\pm$.0} & 80.7\,{\tiny$\pm$.4} & 90.1\,{\tiny$\pm$.2} \\
SCoPE~\cite{yin2026scope} & 36.1\,{\tiny$\pm$.9} & 85.6\,{\tiny$\pm$.2} & 55.2\,{\tiny$\pm$1.0} & 75.8\,{\tiny$\pm$.5} & 36.5\,{\tiny$\pm$1.0} & 85.5\,{\tiny$\pm$.4} & 52.4\,{\tiny$\pm$1.3} & 74.6\,{\tiny$\pm$1.0} & 52.6\,{\tiny$\pm$.4} & 89.3\,{\tiny$\pm$.1} & 72.9\,{\tiny$\pm$1.0} & 86.3\,{\tiny$\pm$.5} \\
\ours & \cellcolor{gapgreen!20}65.0\,{\tiny$\pm$.7} & \cellcolor{gapgreen!30}92.2\,{\tiny$\pm$.3} & \cellcolor{gapgreen!30}79.4\,{\tiny$\pm$.9} & \cellcolor{gapgreen!30}89.3\,{\tiny$\pm$.6} & \cellcolor{gapgreen!30}67.7\,{\tiny$\pm$.4} & \cellcolor{gapgreen!30}93.0\,{\tiny$\pm$.1} & \cellcolor{gapgreen!30}81.8\,{\tiny$\pm$.7} & \cellcolor{gapgreen!30}\textbf{90.9}\,{\tiny$\pm$.4} & \cellcolor{gapgreen!10}69.1\,{\tiny$\pm$.2} & \cellcolor{gapgreen!10}93.3\,{\tiny$\pm$.0} & \cellcolor{gapgreen!30}\textbf{83.7}\,{\tiny$\pm$.4} & \cellcolor{gapgreen!30}\textbf{91.6}\,{\tiny$\pm$.2} \\
\ours, per-frame cameras & \cellcolor{gapgreen!30}\textbf{66.3}\,{\tiny$\pm$1.2} & \cellcolor{gapgreen!30}\textbf{92.5}\,{\tiny$\pm$.3} & \cellcolor{gapgreen!30}\textbf{80.3}\,{\tiny$\pm$.9} & \cellcolor{gapgreen!30}\textbf{89.9}\,{\tiny$\pm$.6} & \cellcolor{gapgreen!30}\textbf{68.1}\,{\tiny$\pm$.2} & \cellcolor{gapgreen!30}\textbf{93.1}\,{\tiny$\pm$.1} & \cellcolor{gapgreen!30}\textbf{82.0}\,{\tiny$\pm$.5} & \cellcolor{gapgreen!30}\textbf{90.9}\,{\tiny$\pm$.4} & \cellcolor{gapgreen!30}\textbf{69.7}\,{\tiny$\pm$.2} & \cellcolor{gapgreen!30}\textbf{93.4}\,{\tiny$\pm$.1} & \cellcolor{gapgreen!30}\textbf{83.7}\,{\tiny$\pm$.4} & \cellcolor{gapgreen!30}\textbf{91.6}\,{\tiny$\pm$.2} \\
\bottomrule
\end{tabular}}
\end{table*}

\begin{table*}[t]
\centering
\caption{\textbf{Multi-image-to-video, pose errors, controllability and image quality} (\cref{tab:i2v}). Mean $\pm$ std over 5 sampling seeds. RotErr: rotation error ($^\circ$). TransErr: camera-center error after one scale fit per video. Ctrl.: camera controllability (per frame $100\sqrt{(1-\min(\mathrm{RotErr},15^\circ)/15^\circ)(1-\min(e_t,0.5)/0.5)}$, $e_t$ the scale-fitted camera-center error divided by twice the mean requested displacement). Shading, paired $t$-test over the sampling seeds: \gsw{30}~not significantly worse than the best ($p\geq0.05$), \gsw{20}~$p<0.05$, \gsw{10}~$p<0.01$, \gsw{0}~$p<0.001$. Gray: Cosmos3-Nano without camera module, in text-to-video only (\cref{sec:supp_native}), not tested.}
\label{tab:supp_cosmos_err}
\setlength{\tabcolsep}{3pt}
\resizebox{\textwidth}{!}{%
\begin{tabular}{lccccccccccccccc}
\toprule
& \multicolumn{4}{c}{I2V} & \multicolumn{5}{c}{Posed images, off-trajectory} & \multicolumn{5}{c}{Posed images, on-trajectory} & T2V \\
\cmidrule(lr){2-5}\cmidrule(lr){6-10}\cmidrule(lr){11-15}\cmidrule(lr){16-16}
Method & RotErr$\downarrow$ & TransErr$\downarrow$ & Ctrl.$\uparrow$ & FID$\downarrow$ & RotErr$\downarrow$ & TransErr$\downarrow$ & Ctrl.$\uparrow$ & LPIPS$\downarrow$ & FID$\downarrow$ & RotErr$\downarrow$ & TransErr$\downarrow$ & Ctrl.$\uparrow$ & LPIPS$\downarrow$ & FID$\downarrow$ & FID$\downarrow$ \\
\midrule
Pl\"ucker modulation & 0.72\,{\tiny$\pm$.03} & 0.052\,{\tiny$\pm$.001} & 95.4\,{\tiny$\pm$.1} & \cellcolor{gapgreen!30}15.8\,{\tiny$\pm$.4} & 0.70\,{\tiny$\pm$.04} & 0.051\,{\tiny$\pm$.002} & 95.5\,{\tiny$\pm$.1} & 0.318\,{\tiny$\pm$.001} & 17.5\,{\tiny$\pm$.2} & 0.47\,{\tiny$\pm$.01} & 0.032\,{\tiny$\pm$.001} & 97.1\,{\tiny$\pm$.0} & 0.134\,{\tiny$\pm$.002} & \cellcolor{gapgreen!10}4.7\,{\tiny$\pm$.1} & 80.4\,{\tiny$\pm$.8} \\
UCPE~\cite{zhang2026ucpe} & 0.56\,{\tiny$\pm$.01} & 0.043\,{\tiny$\pm$.002} & 96.2\,{\tiny$\pm$.1} & \cellcolor{gapgreen!30}15.5\,{\tiny$\pm$.4} & 0.54\,{\tiny$\pm$.01} & 0.042\,{\tiny$\pm$.002} & 96.4\,{\tiny$\pm$.1} & 0.297\,{\tiny$\pm$.002} & 17.3\,{\tiny$\pm$.6} & 0.41\,{\tiny$\pm$.01} & 0.029\,{\tiny$\pm$.001} & 97.4\,{\tiny$\pm$.0} & 0.129\,{\tiny$\pm$.001} & 4.8\,{\tiny$\pm$.1} & \cellcolor{gapgreen!10}81.0\,{\tiny$\pm$2.0} \\
SCoPE~\cite{yin2026scope} & 1.22\,{\tiny$\pm$.06} & 0.073\,{\tiny$\pm$.002} & 92.8\,{\tiny$\pm$.2} & \cellcolor{gapgreen!30}15.7\,{\tiny$\pm$.4} & 1.27\,{\tiny$\pm$.12} & 0.075\,{\tiny$\pm$.003} & 92.4\,{\tiny$\pm$.4} & 0.373\,{\tiny$\pm$.003} & 18.3\,{\tiny$\pm$.3} & 0.65\,{\tiny$\pm$.02} & 0.040\,{\tiny$\pm$.002} & 96.1\,{\tiny$\pm$.1} & 0.167\,{\tiny$\pm$.003} & 5.0\,{\tiny$\pm$.1} & 77.8\,{\tiny$\pm$.9} \\
\ours & \cellcolor{gapgreen!30}0.44\,{\tiny$\pm$.04} & \cellcolor{gapgreen!30}0.031\,{\tiny$\pm$.002} & \cellcolor{gapgreen!30}97.0\,{\tiny$\pm$.3} & \cellcolor{gapgreen!30}\textbf{15.3}\,{\tiny$\pm$.4} & \cellcolor{gapgreen!30}\textbf{0.36}\,{\tiny$\pm$.01} & \cellcolor{gapgreen!30}0.027\,{\tiny$\pm$.002} & \cellcolor{gapgreen!30}\textbf{97.6}\,{\tiny$\pm$.1} & \cellcolor{gapgreen!30}0.250\,{\tiny$\pm$.002} & \cellcolor{gapgreen!30}\textbf{15.9}\,{\tiny$\pm$.4} & \cellcolor{gapgreen!10}0.33\,{\tiny$\pm$.00} & \cellcolor{gapgreen!30}\textbf{0.024}\,{\tiny$\pm$.001} & \cellcolor{gapgreen!20}97.8\,{\tiny$\pm$.0} & 0.108\,{\tiny$\pm$.000} & \cellcolor{gapgreen!30}\textbf{4.5}\,{\tiny$\pm$.0} & \cellcolor{gapgreen!30}\textbf{73.4}\,{\tiny$\pm$.2} \\
\ours, per-frame cameras & \cellcolor{gapgreen!30}\textbf{0.42}\,{\tiny$\pm$.03} & \cellcolor{gapgreen!30}\textbf{0.029}\,{\tiny$\pm$.002} & \cellcolor{gapgreen!30}\textbf{97.2}\,{\tiny$\pm$.2} & \cellcolor{gapgreen!30}15.6\,{\tiny$\pm$.2} & \cellcolor{gapgreen!10}0.38\,{\tiny$\pm$.01} & \cellcolor{gapgreen!30}\textbf{0.026}\,{\tiny$\pm$.001} & \cellcolor{gapgreen!30}\textbf{97.6}\,{\tiny$\pm$.1} & \cellcolor{gapgreen!30}\textbf{0.249}\,{\tiny$\pm$.002} & \cellcolor{gapgreen!30}16.1\,{\tiny$\pm$.4} & \cellcolor{gapgreen!30}\textbf{0.32}\,{\tiny$\pm$.01} & \cellcolor{gapgreen!30}\textbf{0.024}\,{\tiny$\pm$.001} & \cellcolor{gapgreen!30}\textbf{97.9}\,{\tiny$\pm$.0} & \cellcolor{gapgreen!30}\textbf{0.106}\,{\tiny$\pm$.001} & \cellcolor{gapgreen!20}4.6\,{\tiny$\pm$.1} & \cellcolor{gapgreen!20}76.7\,{\tiny$\pm$1.8} \\
\midrule
\gry{Without camera module} & -- & -- & -- & -- & -- & -- & -- & -- & -- & -- & -- & -- & -- & -- & \gry{70.0\,{\tiny$\pm$1.9}} \\
\bottomrule
\end{tabular}}
\end{table*}

\myparagraph{Camera logits.}
\Cref{tab:supp_logits} details the camera-logit ablation of \cref{sec:analysis}, with the camera queries and keys of \cref{sec:supp_impl}.
In image-to-video, camera logits lower AUC@5 with one ray camera per latent, for both ray frames, and raise it with per-frame ray cameras, significantly only on RealEstate10K with smallest-rotation frames.
In multi-image-to-video, the two runs share code, data and schedule, and camera logits only speed up the first 1k iterations.

\begin{table*}[t]
\centering
\caption{\textbf{Camera logits.} Top: image-to-video (\cref{tab:scope}), AUC@5$\uparrow$. Bottom: multi-image-to-video with per-frame ray cameras, mean $\pm$ std over 5 sampling seeds (matched pair of runs), and in the last rows the in-training AUC@5 on the 64 validation clips of \cref{fig:adapt}. Bold: the better of each pair. Shading, against the better of each pair, paired bootstrap over the test clips (top) or the validation clips (in-training rows) and paired $t$-test over the sampling seeds (other rows): \gsw{30}~not significantly worse ($p\geq0.05$), \gsw{20}~$p<0.05$, \gsw{10}~$p<0.01$, \gsw{0}~$p<0.001$.}
\label{tab:supp_logits}
\small
\begin{tabular}{lcccc}
\toprule
& \multicolumn{2}{c}{RealEstate10K} & \multicolumn{2}{c}{PanShot} \\
\cmidrule(lr){2-3}\cmidrule(lr){4-5}
Ray cameras & values only & + logits & values only & + logits \\
\midrule
UCPE's ray frames, 1 / latent & \cellcolor{gapgreen!30}\textbf{39.1} & \cellcolor{gapgreen!30}38.0 & \cellcolor{gapgreen!30}\textbf{22.4} & \cellcolor{gapgreen!30}19.6 \\
smallest rotation, 1 / latent (\ours) & \cellcolor{gapgreen!30}\textbf{38.2} & \cellcolor{gapgreen!10}35.3 & \cellcolor{gapgreen!30}\textbf{23.4} & \cellcolor{gapgreen!30}20.7 \\
smallest rotation, per frame & \cellcolor{gapgreen!20}35.4 & \cellcolor{gapgreen!30}\textbf{37.2} & \cellcolor{gapgreen!30}20.4 & \cellcolor{gapgreen!30}\textbf{22.0} \\
\midrule
& \multicolumn{2}{c}{values only} & \multicolumn{2}{c}{+ logits} \\
\midrule
AUC@5$\uparrow$, I2V & \multicolumn{2}{c}{\cellcolor{gapgreen!30}\textbf{66.33}\,{\tiny$\pm$1.16}} & \multicolumn{2}{c}{\cellcolor{gapgreen!30}65.99\,{\tiny$\pm$0.80}} \\
AUC@5$\uparrow$, off-trajectory & \multicolumn{2}{c}{\cellcolor{gapgreen!30}\textbf{68.12}\,{\tiny$\pm$0.16}} & \multicolumn{2}{c}{\cellcolor{gapgreen!30}68.08\,{\tiny$\pm$0.20}} \\
AUC@5$\uparrow$, on-trajectory & \multicolumn{2}{c}{\cellcolor{gapgreen!30}69.71\,{\tiny$\pm$0.25}} & \multicolumn{2}{c}{\cellcolor{gapgreen!30}\textbf{69.82}\,{\tiny$\pm$0.21}} \\
LPIPS$\downarrow$, off-trajectory & \multicolumn{2}{c}{\cellcolor{gapgreen!30}\textbf{0.249}\,{\tiny$\pm$.002}} & \multicolumn{2}{c}{\cellcolor{gapgreen!30}0.252\,{\tiny$\pm$.003}} \\
LPIPS$\downarrow$, on-trajectory & \multicolumn{2}{c}{\cellcolor{gapgreen!30}\textbf{0.106}\,{\tiny$\pm$.001}} & \multicolumn{2}{c}{\cellcolor{gapgreen!20}0.107\,{\tiny$\pm$.001}} \\
FID$\downarrow$, text-to-video & \multicolumn{2}{c}{\cellcolor{gapgreen!30}\textbf{76.70}\,{\tiny$\pm$1.82}} & \multicolumn{2}{c}{\cellcolor{gapgreen!30}77.78\,{\tiny$\pm$1.28}} \\
In-training AUC@5$\uparrow$, at 1k & \multicolumn{2}{c}{23.5} & \multicolumn{2}{c}{\cellcolor{gapgreen!30}\textbf{32.4}} \\
\quad at 2k & \multicolumn{2}{c}{\cellcolor{gapgreen!30}54.9} & \multicolumn{2}{c}{\cellcolor{gapgreen!30}\textbf{56.0}} \\
\quad at 4k & \multicolumn{2}{c}{\cellcolor{gapgreen!30}\textbf{68.0}} & \multicolumn{2}{c}{\cellcolor{gapgreen!30}\textbf{68.0}} \\
\bottomrule
\end{tabular}
\end{table*}

\myparagraph{Placement.}
\Cref{tab:supp_cosmos_placement} extends the Cosmos3-Nano columns of \cref{tab:placement} to all metrics and tasks.
Its in-head arm is trained with camera logits, which match values only at convergence (\cref{tab:supp_logits}), so its camera queries and keys double the 94M camera parameters of \ours to 189M.
Its branch uses the per-frame ray cameras of \ours instead of UCPE's encoding, hence 57.2 instead of 56.9 AUC@5 in image-to-video (\cref{tab:i2v}).

\begin{table*}[t]
\centering
\caption{\textbf{Placement in multi-image-to-video.} The same per-frame ray cameras and scale conditioning, in a parallel camera-attention branch or in the pretrained heads (\ours, trained with camera logits), with the same code and training. DL3DV, 134 test scenes, mean $\pm$ std over 5 sampling seeds. RotErr: per-frame rotation error ($^\circ$). TransErr: per-frame camera-center error after one scale fit per video, which captures the magnitude of the motion along the path. PosAUC: position AUC at 5\% and 10\% of the path length. LPIPS only with posed images (\cref{sec:supp_metrics}). Ctrl.: camera controllability as in \cref{tab:supp_cosmos_err}. FID per task. Shading, paired $t$-test over the sampling seeds against the better placement in each task: \gsw{30}~not significantly worse ($p\geq0.05$), \gsw{20}~$p<0.05$, \gsw{10}~$p<0.01$, \gsw{0}~$p<0.001$.}
\label{tab:supp_cosmos_placement}
\small
\setlength{\tabcolsep}{2.5pt}
\begin{tabular}{lcccccc}
\toprule
& \multicolumn{2}{c}{I2V} & \multicolumn{2}{c}{Off-trajectory} & \multicolumn{2}{c}{On-trajectory} \\
\cmidrule(lr){2-3}\cmidrule(lr){4-5}\cmidrule(lr){6-7}
Metric & branch & in the heads & branch & in the heads & branch & in the heads \\
\midrule
AUC@5$\uparrow$ & 57.19\,{\tiny$\pm$0.67} & \cellcolor{gapgreen!30}\textbf{67.57}\,{\tiny$\pm$0.45} & 58.35\,{\tiny$\pm$0.72} & \cellcolor{gapgreen!30}\textbf{68.32}\,{\tiny$\pm$0.35} & 65.68\,{\tiny$\pm$0.41} & \cellcolor{gapgreen!30}\textbf{70.13}\,{\tiny$\pm$0.08} \\
AUC@30$\uparrow$ & 90.77\,{\tiny$\pm$0.20} & \cellcolor{gapgreen!30}\textbf{92.96}\,{\tiny$\pm$0.28} & 91.17\,{\tiny$\pm$0.10} & \cellcolor{gapgreen!30}\textbf{92.97}\,{\tiny$\pm$0.20} & 92.43\,{\tiny$\pm$0.10} & \cellcolor{gapgreen!30}\textbf{93.52}\,{\tiny$\pm$0.02} \\
RotErr$\downarrow$ & 0.564\,{\tiny$\pm$.022} & \cellcolor{gapgreen!30}\textbf{0.440}\,{\tiny$\pm$.027} & 0.524\,{\tiny$\pm$.028} & \cellcolor{gapgreen!30}\textbf{0.370}\,{\tiny$\pm$.006} & 0.390\,{\tiny$\pm$.008} & \cellcolor{gapgreen!30}\textbf{0.321}\,{\tiny$\pm$.002} \\
TransErr$\downarrow$ & 0.043\,{\tiny$\pm$.002} & \cellcolor{gapgreen!30}\textbf{0.029}\,{\tiny$\pm$.001} & 0.042\,{\tiny$\pm$.002} & \cellcolor{gapgreen!30}\textbf{0.027}\,{\tiny$\pm$.001} & 0.028\,{\tiny$\pm$.001} & \cellcolor{gapgreen!30}\textbf{0.024}\,{\tiny$\pm$.000} \\
PosAUC@5\%$\uparrow$ & 71.92\,{\tiny$\pm$0.99} & \cellcolor{gapgreen!30}\textbf{80.60}\,{\tiny$\pm$0.63} & 72.39\,{\tiny$\pm$1.12} & \cellcolor{gapgreen!30}\textbf{81.67}\,{\tiny$\pm$0.44} & 80.40\,{\tiny$\pm$0.32} & \cellcolor{gapgreen!30}\textbf{84.04}\,{\tiny$\pm$0.11} \\
PosAUC@10\%$\uparrow$ & 85.67\,{\tiny$\pm$0.57} & \cellcolor{gapgreen!30}\textbf{90.20}\,{\tiny$\pm$0.39} & 86.15\,{\tiny$\pm$0.56} & \cellcolor{gapgreen!30}\textbf{90.63}\,{\tiny$\pm$0.41} & 89.98\,{\tiny$\pm$0.18} & \cellcolor{gapgreen!30}\textbf{91.84}\,{\tiny$\pm$0.04} \\
Ctrl.$\uparrow$ & 96.24\,{\tiny$\pm$0.22} & \cellcolor{gapgreen!30}\textbf{97.23}\,{\tiny$\pm$0.17} & 96.49\,{\tiny$\pm$0.09} & \cellcolor{gapgreen!30}\textbf{97.56}\,{\tiny$\pm$0.08} & 97.42\,{\tiny$\pm$0.03} & \cellcolor{gapgreen!30}\textbf{97.88}\,{\tiny$\pm$0.01} \\
LPIPS$\downarrow$ & -- & -- & 0.293\,{\tiny$\pm$.003} & \cellcolor{gapgreen!30}\textbf{0.248}\,{\tiny$\pm$.004} & 0.125\,{\tiny$\pm$.001} & \cellcolor{gapgreen!30}\textbf{0.105}\,{\tiny$\pm$.001} \\
FID$\downarrow$ & \cellcolor{gapgreen!30}\textbf{15.35}\,{\tiny$\pm$0.26} & \cellcolor{gapgreen!20}15.84\,{\tiny$\pm$0.24} & \cellcolor{gapgreen!30}16.78\,{\tiny$\pm$0.33} & \cellcolor{gapgreen!30}\textbf{16.26}\,{\tiny$\pm$0.69} & 4.73\,{\tiny$\pm$0.08} & \cellcolor{gapgreen!30}\textbf{4.44}\,{\tiny$\pm$0.09} \\
\midrule
\multicolumn{7}{l}{Text-to-video without camera input: FID$\downarrow$ 80.74\,{\tiny$\pm$1.37} (branch) vs.\ \textbf{77.24}\,{\tiny$\pm$1.50} (in the heads).} \\
\bottomrule
\end{tabular}
\end{table*}

\myparagraph{Per-frame cameras and motion within a latent.}
For every generated video we compare the pose AUC@5 against the requested trajectory with the AUC@5 against the same trajectory whose three inner frames per latent are interpolated between the frames that bound the latent (rotation by spherical interpolation, center linearly).
A positive difference means that the video follows the camera motion within a latent.
With \mbox{VGGT-$\Omega$} in multi-image-to-video (134 DL3DV scenes, 5 sampling seeds, image-to-video and on-trajectory tasks), the difference is $+0.85$ [0.72, 0.99] for the recorded videos, the most this estimator resolves, $+0.09$ and $+0.18$ for the per-frame variant, and $-0.25$ and $-0.24$ for one camera per latent.
The per-frame variant thus gains 0.38 [0.33, 0.43] more than one camera per latent, with a larger gain on 86\% of the scene--task pairs, and its rotation error within a latent is 13\% lower.
In image-to-video, with ViPE, the per-frame variant gains 0.13 [0.06, 0.19] (RealEstate10K) and 0.43 [0.22, 0.65] (PanShot) more than one camera per latent, in the same direction.

\section{How the camera reaches each token}
\label{sec:supp_mechanism}

This section details the analyses of \cref{sec:analysis}, all on the models of \cref{tab:scope} (10k iterations) and on RealEstate10K test clips (24 for the attention probe, 23 for the perturbations, 21 under a wrong trajectory and 32 for the edited camera), with ground-truth latents noised to $\sigma=0.85$ unless stated otherwise and correspondences tracked by RAFT~\cite{teed2020raft} with a forward--backward check.

\begin{figure}[h]
\centering
\includegraphics[width=\linewidth]{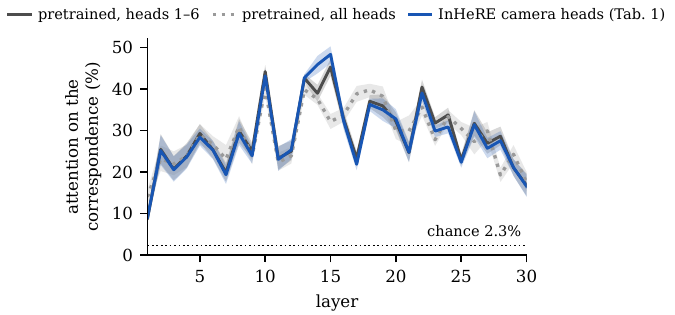}
\caption{\textbf{Correspondences in the pretrained backbone.} Share of the attention of query tokens in frames 20, 40, 60 and 80 to an earlier frame that falls on the $3\times3$ tokens around the optical-flow correspondence, per layer, for the pretrained 5B backbone without camera module and for the camera heads of \ours in \cref{tab:scope} (24 RealEstate10K test clips, $\sigma=0.85$, bands: 95\% intervals over clips).}
\label{fig:supp_pretrained_corr}
\end{figure}

\myparagraph{Correspondences in the pretrained backbone.}
\Cref{fig:supp_pretrained_corr} repeats the attention probe of \cref{fig:analysis}b on the pretrained backbone, without any camera module.
Its heads 1 to 6, which become the camera heads of \ours, put 45.3\% [43.2, 47.2] of their attention on the correspondence at layer 15, 20 times chance, and all 24 heads reach 40.1\% at layer 10.
After fine-tuning with \ours, the same heads reach 48.3\% [46.2, 50.3], a gain of 3.1 [2.7, 3.5] points on the same clips.
Fine-tuning thus barely changes where these heads attend.

\begin{figure*}[h]
\centering
\includegraphics[width=\linewidth]{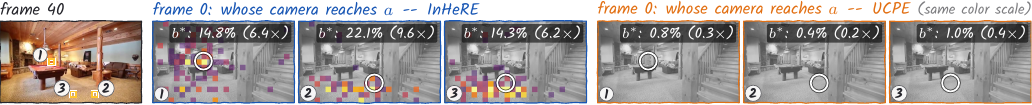}
\caption{\textbf{Whose camera reaches a token.} Dependence of the prediction at a token $a$ of frame 40 (left) on the camera that each token of frame 0 delivers to the tokens that read it, for \ours and UCPE on one color scale (image-to-video models of \cref{tab:scope}, exact first-order derivative at $\sigma=0.85$). Circle: the correspondence $b^*$ of $a$ from optical flow. Tags: share within its $3\times3$ tokens and ratio to chance. In \ours the camera of the correspondence reaches $a$ directly (14\% of the dependence over 233 tokens of 23 clips, 6.3$\times$ chance), whereas in UCPE it is spread out and about 140$\times$ weaker (\cref{sec:analysis}).}
\label{fig:reverse}
\end{figure*}

\myparagraph{Whose camera reaches a token.}
When the camera is followed, the prediction at a token $a$ should depend on the camera of its correspondence $b^*$, the token of another frame that shows the same scene point.
We measure this dependence by changing the camera of frame-0 tokens slightly, shifting their camera center by $0.05$ near-depth units along the camera's $x$ axis, and computing the exact first-order change of the denoiser's prediction.
In both \ours and UCPE, the camera matrix $\D_b$ of a token $b$ has two roles, and we perturb one role at a time.
In its \emph{delivered} role, $\D_b^{-1}$ transforms the camera values (and, in UCPE, the keys) that $b$ sends to the tokens that attend to it.
In its \emph{own} role, $\D_b$ transforms what $b$ itself receives.
The reverse direction gives, for a token $a$ of frame 40, the dependence of its prediction on the camera of every frame-0 token (\cref{fig:reverse}).
The forward direction gives, for a $3\times3$ patch $W$ of frame-0 tokens around a point, the change of the prediction over frame 40.
Both are computed by reverse-mode and forward-mode differentiation, because finite differences of the bf16 model are dominated by rounding.
The two directions agree on the same pairs (correlation 0.995), and at the first camera layer the change of the camera output equals the attention on $W$ times the change of its values.
\Cref{tab:supp_perturb} reports the share of the response that falls on the $3\times3$ tokens around the correspondence, for 233 points (chance 2.3\%).
In \ours, the camera that a token delivers reaches its correspondences directly, with 14\% of the reverse dependence on them, whereas in UCPE it is spread over the frame and more than a hundred times weaker.
Perturbing the camera in all its roles localizes equally in both models, because UCPE's camera enters each token's own features, which the pretrained heads of later layers then carry to its correspondences.

\begin{table*}[t]
\centering
\caption{\textbf{Whose camera reaches a token.} Share of the first-order response on the $3\times3$ tokens around the correspondence (chance 2.3\%), with 95\% bootstrap intervals over clips, and the magnitude of \ours's response relative to UCPE's. Bold: the larger share where the intervals do not overlap.}
\label{tab:supp_perturb}
\small
\begin{tabular}{llccc}
\toprule
Direction & Camera role & \ours & UCPE & magnitude ratio \\
\midrule
reverse & delivered & \textbf{14.4\%} [13.0, 15.9] & 2.0\% [1.5, 2.7] & 138$\times$ [94, 204] \\
reverse & own & 10.1$\times$ chance & 9.7$\times$ chance & 3.1$\times$ \\
reverse & all & 10.1$\times$ chance & 9.7$\times$ chance & 3.3$\times$ [3.1, 3.4] \\
forward & delivered & \textbf{9.4\%} [8.4, 10.4] & 2.3\% [2.1, 2.6] & 167$\times$ [128, 217] \\
forward & all & 5.5$\times$ chance & 5.3$\times$ chance & 3.4$\times$ [3.2, 3.6] \\
\bottomrule
\end{tabular}
\end{table*}

\myparagraph{Attention under a wrong trajectory.}
We condition the same noisy latents on the real trajectory and on a wrong one that adds a pan growing to $20^\circ$ at frame 40, and read the attention from tokens of frame 40 to the clean first frame.
Following the wrong camera, a token should read from the correspondence of the pixel the wrong camera points at, which we obtain from the tracks without depth since the edit is a rotation.
\Cref{tab:supp_steer} reports how much attention moves there (1{,}473 query tokens whose two locations do not overlap).
Content decides where tokens read at low noise.
At high noise, all three cameras steer the attention of the pretrained heads, \ours the most at $\sigma\le0.95$.
In \ours the attention starts to move only at layer 11, after the camera values of earlier layers have entered the token features, since the camera never enters the logits.
UCPE's branch attention itself does not move, and SCoPE's rays, which enter every logit, steer the least.

\begin{table}[h]
\centering
\caption{\textbf{Attention under a wrong trajectory.} Increase of the attention mass (percentage points) at the location implied by the wrong camera, at each model's best layer, and increase of the denoising loss. Bold: largest in each row and block.}
\label{tab:supp_steer}
\resizebox{\linewidth}{!}{%
\begin{tabular}{lcccccc}
\toprule
& \multicolumn{3}{c}{Attention moved (points)} & \multicolumn{3}{c}{Loss increase} \\
\cmidrule(lr){2-4}\cmidrule(lr){5-7}
$\sigma$ & \ours & UCPE & SCoPE & \ours & UCPE & SCoPE \\
\midrule
0.70 & \textbf{1.9} & 0.5 & 0.6 & \textbf{0.8\%} & 0.3\% & $-0.1$\% \\
0.85 & \textbf{3.1} & 1.2 & 0.8 & \textbf{4.7\%} & 2.7\% & 0.6\% \\
0.95 & \textbf{5.8} & 4.1 & 2.1 & \textbf{27\%} & 22\% & 11\% \\
0.98 & 15.7 & \textbf{19.1} & 7.3 & \textbf{59\%} & 50\% & 29\% \\
\bottomrule
\end{tabular}}
\end{table}

\myparagraph{Following an edited camera.}
To check that the conditioning steers the generated content, we replace the trajectory of 32 RealEstate10K test clips by a pan in place that turns the camera by $20^\circ$ over the clip and estimate the achieved rotation from the generated video.
Consecutive frames are matched by optical flow, and the rotation of each pair is fitted to the matched rays (Kabsch), which recovers synthetic pans to within $0.05^\circ$.
\Cref{tab:supp_pan} reports the achieved pan.
All three models follow the edit, \ours with the smallest error, and SCoPE turns too little.
The residual rotation of \ours at frame 80 is lower than UCPE's on 27 of the 32 clips ($-0.51^\circ$ [$-0.67$, $-0.36$]) and lower than SCoPE's on all of them.
A pan in place leaves the camera centers at the origin, so SCoPE's ray moments vanish and its rays carry only their directions, as in the first frame of every training clip.
UCPE and \ours receive pure rotations.

\begin{table}[h]
\centering
\caption{\textbf{Pan in place.} Achieved pan (degrees) at frames 40 and 80 (requested $10^\circ$ and $20^\circ$), mean absolute error at frame 80, and residual rotation at frame 80.}
\label{tab:supp_pan}
\small
\begin{tabular}{lcccc}
\toprule
Method & frame 40 & frame 80 & $|$error$|\downarrow$ & residual$\downarrow$ \\
\midrule
UCPE & 10.0 & 20.3 & 0.7 & 1.01 \\
SCoPE & 7.9 & 16.7 & 3.6 & 3.95 \\
\ours & 9.9 & 20.0 & 0.3 & 0.50 \\
\bottomrule
\end{tabular}
\end{table}

\section{Image-to-video details}
\label{sec:supp_scope}

We describe how we ran SCoPE's code on the 5B backbone and added UCPE to it, and the data and evaluation of this task.

\myparagraph{Port.}
SCoPE's public code fine-tunes the high-noise expert of its released 14B model.
We port its training to the single 5B model of its paper's ablations, in image-to-video mode with the first frame fused into the latents, keeping its data loaders, camera unit, near-depth normalization, log-scale augmentation ($p=0.3$, range $[-1.2,1.6]$), timestep sampling over the full range and loss weighting.
Training uses fully sharded data parallelism with bf16 compute and fp32 master weights.
All methods use the released configuration and the optimizer of SCoPE's paper, with one learning rate for all parameter groups (\cref{tab:supp_training}).
\ours replaces SCoPE's camera unit by ray cameras computed from the same pinhole rays (SCoPE's patch grid and focal length) and by its camera channels.
The trainable backbone weights are identical (3.78B), for 3.86B (SCoPE) and 3.92B (\ours) trainable parameters in total.

\myparagraph{Ray frames.}
The in-head rows of \cref{tab:placement} use UCPE's ray frames.
With the smallest-rotation frames of \ours (\cref{tab:scope}), AUC@5 is 0.9 points lower on RealEstate10K (38.2 vs.\ 39.1) and 1.0 point higher on PanShot (23.4 vs.\ 22.4), the other pose and position AUCs differ by at most 1.0 point, and the RealEstate10K FVD is 65.6 vs.\ 67.7.

\begin{figure*}[h]
\centering
\includegraphics[width=\linewidth]{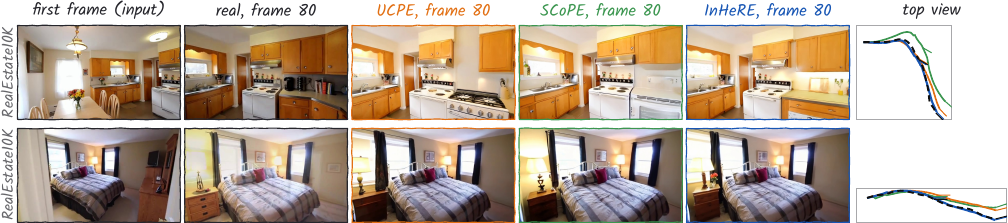}
\caption{\textbf{Following the requested camera} (image-to-video). First frame, last generated frame of each method next to the real one, and top views of the estimated camera paths (dashed: requested).}
\label{fig:qualitative_scope}
\end{figure*}

\myparagraph{Qualitative results.}
\Cref{fig:qualitative_scope} compares the methods on two RealEstate10K test clips.

\myparagraph{UCPE port.}
We port UCPE's adapter from its official code, with one eighth of the model width in every block (3 heads of 128 channels, the compression 8 of \cref{sec:scope}), GTA-style transforms of queries, keys, values and outputs by per-token world-to-ray matrices on half of each head's channels and 2D rotary embeddings over the patch grid on the other half.
Each latent uses the ray frames of its frame $4l$, computed from the same pinhole rays as the other methods.
The camera transforms run in float32.
Its training step costs the same as that of \ours (forward 0.81 vs.\ 0.83\,s, backward 1.93 vs.\ 2.02\,s on one A100).

\myparagraph{Data.}
RealEstate10K: official camera files (OpenCV camera-to-world poses and pixel intrinsics) with frames extracted at the official timestamps, and 10{,}000 training clips with at least 81 frames (SCoPE: ``about 10K'').
DL3DV: official COLMAP poses with the undistorted frames at quarter resolution and their pinhole intrinsics (SCoPE's camera unit is pinhole), 8{,}882 scenes.
PanShot: the pinhole clips (SCoPE's loader default), 11{,}907 clips.
Near depths are estimated with SCoPE's script for every training and test clip, and 34 PanShot clips without a valid estimate are skipped.
Two changes concern only throughput, concurrent frame reading and a faster memory layout for the 3D convolutions of the autoencoder (2.7$\times$ faster encoding), and leave the training tensors identical.

\myparagraph{Evaluation.}
Clips are loaded with SCoPE's loaders with deterministic frame selection (81 frames spread over each RealEstate10K clip).
ViPE runs on the generated and on the ground-truth videos with the same settings.
FVD uses UCPE's I3D implementation on full and center-cropped frames, FID is per frame, and CLIP-T is the LongCLIP text score used by UCPE, since PanShot captions exceed CLIP's 77 tokens.
\Cref{tab:supp_scope} compares the checkpoints after 5k and 10k iterations.
After 5k iterations, the AUC@5 of \ours is 1.7 to 2.1 times UCPE's and already higher than SCoPE's after 10k.

\begin{table*}[t]
\centering
\caption{\textbf{Adaptation in image-to-video.} Checkpoints after 5k and 10k iterations. Pose AUC at 5$^\circ$ and 30$^\circ$, position AUC at 5\% and 10\% of the path length. RealEstate10K: a 120-clip subset of the test clips, the same for every row. PanShot: all 89 test clips. Bold: best per block. Shading, paired bootstrap over test clips in each block: \gsw{30}~not significantly worse than the best ($p\geq0.05$), \gsw{20}~$p<0.05$, \gsw{10}~$p<0.01$, \gsw{0}~$p<0.001$.}
\label{tab:supp_scope}
\small
\begin{tabular}{llcccccccc}
\toprule
& & \multicolumn{4}{c}{RealEstate10K (120)} & \multicolumn{4}{c}{PanShot} \\
\cmidrule(lr){3-6}\cmidrule(lr){7-10}
& & \multicolumn{2}{c}{Pose AUC$\uparrow$} & \multicolumn{2}{c}{Pos.\ AUC$\uparrow$} & \multicolumn{2}{c}{Pose AUC$\uparrow$} & \multicolumn{2}{c}{Pos.\ AUC$\uparrow$} \\
\cmidrule(lr){3-4}\cmidrule(lr){5-6}\cmidrule(lr){7-8}\cmidrule(lr){9-10}
Iter. & Method & @5$^\circ$ & @30$^\circ$ & @5\% & @10\% & @5$^\circ$ & @30$^\circ$ & @5\% & @10\% \\
\midrule
5k & UCPE~\cite{zhang2026ucpe} & 10.6 & 68.4 & 21.5 & 43.9 & 7.1 & 47.8 & 16.6 & 34.1 \\
5k & SCoPE~\cite{yin2026scope} & 5.9 & 57.3 & 16.4 & 34.6 & 2.6 & 39.4 & 12.7 & 27.0 \\
5k & \ours & \cellcolor{gapgreen!30}\textbf{22.2} & \cellcolor{gapgreen!30}\textbf{79.3} & \cellcolor{gapgreen!30}\textbf{34.5} & \cellcolor{gapgreen!30}\textbf{58.2} & \cellcolor{gapgreen!30}\textbf{12.0} & \cellcolor{gapgreen!30}\textbf{54.8} & \cellcolor{gapgreen!30}\textbf{23.7} & \cellcolor{gapgreen!30}\textbf{43.1} \\
5k & \ours, per-frame cameras & 17.1 & 73.1 & 27.3 & 51.4 & \cellcolor{gapgreen!20}9.1 & \cellcolor{gapgreen!20}50.6 & \cellcolor{gapgreen!30}20.7 & \cellcolor{gapgreen!20}38.9 \\
\midrule
10k & UCPE~\cite{zhang2026ucpe} & 29.9 & \cellcolor{gapgreen!20}82.6 & \cellcolor{gapgreen!20}46.1 & \cellcolor{gapgreen!30}67.5 & 17.5 & \cellcolor{gapgreen!20}59.5 & \cellcolor{gapgreen!10}28.9 & \cellcolor{gapgreen!10}49.0 \\
10k & SCoPE~\cite{yin2026scope} & 13.7 & 72.3 & 28.3 & 51.7 & 7.3 & 51.1 & 18.8 & 36.5 \\
10k & \ours & \cellcolor{gapgreen!30}\textbf{35.9} & \cellcolor{gapgreen!30}83.7 & \cellcolor{gapgreen!30}\textbf{49.8} & \cellcolor{gapgreen!30}\textbf{69.8} & \cellcolor{gapgreen!30}\textbf{23.4} & \cellcolor{gapgreen!30}\textbf{63.2} & \cellcolor{gapgreen!30}\textbf{34.4} & \cellcolor{gapgreen!30}\textbf{54.6} \\
10k & \ours, per-frame cameras & \cellcolor{gapgreen!30}35.1 & \cellcolor{gapgreen!30}\textbf{84.6} & \cellcolor{gapgreen!30}49.0 & \cellcolor{gapgreen!30}69.7 & \cellcolor{gapgreen!30}20.4 & \cellcolor{gapgreen!30}61.0 & \cellcolor{gapgreen!30}34.3 & \cellcolor{gapgreen!30}52.6 \\
\midrule
\multicolumn{2}{l}{\gry{Real test videos}} & \gry{69.3} & \gry{91.0} & \gry{75.4} & \gry{84.1} & \gry{49.4} & \gry{72.8} & \gry{58.1} & \gry{69.5} \\
\bottomrule
\end{tabular}
\end{table*}

\section{ReRoPE}
\label{sec:supp_rerope}

ReRoPE~\cite{li2026rerope} brings the camera into the attention logits without new parameters.
It replaces the low-frequency half of the temporal rotary channels of every head by projective camera blocks~\cite{li2025prope} on queries and keys, so that the logit between two tokens depends on the relative projective transform of their cameras.
Unlike \ours, which adds zero-initialized camera values, it thus changes the pretrained model at initialization.
Its public code is for inference only, without training code or image-to-video weights, so we implement it in the code of each task.
We follow its code for the repurposed channels, 20 of the 44 temporal channels of each 128-channel head in image-to-video, and take 24 of the 48 temporal channels of each head in multi-image-to-video.
In both tasks, each latent receives the camera of its last frame relative to the first frame, with the intrinsics of the clip (its inference code uses fixed default intrinsics), and translations are divided by their largest norm, as in its paper.
On 8 test clips, removing the camera of the trained image-to-video model or replacing it by another trajectory raises its denoising loss by 5.1\% and 9.3\% at noise level 0.95, so the model relies on its camera.

\myparagraph{Image-to-video.}
With the recipe of \cref{tab:scope}, ReRoPE is 29.3 [27.4, 31.1] and 17.6 [13.6, 21.7] AUC@5 points below \ours on RealEstate10K and PanShot (paired bootstrap over the test clips).
It is also less accurate than SCoPE on RealEstate10K and on par with it on PanShot.
The recipe of its paper trains only the self-attention weights, with a constant learning rate of $10^{-5}$, gradient clipping at 0.05 and 10\% caption dropout.

\myparagraph{Multi-image-to-video.}
ReRoPE is trained with the 5k-iteration recipe of \cref{tab:i2v}.
In Cosmos3-Nano the caption shares the self-attention with the video, a case that ReRoPE does not address.
We give the caption tokens the identity camera, so the repurposed channels no longer carry the temporal offset between caption and video tokens.
This likely explains its text-to-video FID, the highest of all models (\cref{tab:i2v}).

\section{Further related work}
\label{sec:supp_related}

\myparagraph{Correspondences in video diffusion transformers.}
Nam~\etal~\cite{nam2025emergent} show that the attention of pretrained video diffusion transformers establishes temporal correspondences in specific layers and timesteps, and use it for point tracking.
\ours builds on this property (\cref{fig:supp_pretrained_corr}) to deliver the camera along these correspondences.

\myparagraph{Camera geometry along correspondences.}
Collaborative video diffusion~\cite{kuang2024cvd} generates several videos of a scene under different camera paths and aligns their corresponding frames with epipolar attention in an added synchronization module.
CAT3D~\cite{gao2024cat3d} conditions a multi-view diffusion model on per-pixel camera rays and connects the views with 3D self-attention.
\ours instead keeps the pretrained attention unchanged and adds only camera values, which the pretrained heads read along the correspondences they find.

\myparagraph{Relative camera encodings in attention.}
EscherNet~\cite{kong2024eschernet} applies its camera positional encoding to the queries and keys of every attention block of a multi-view diffusion model, so that the attention depends on relative camera poses.
BulletTime~\cite{wang2026bullettime} controls the world time and the camera pose of a video diffusion model through camera-aware rotary encodings in its attention and camera-conditioned normalization layers.
Like ReRoPE, these methods reach the network through the attention logits.
GTA~\cite{miyato2024gta} and DPPE~\cite{kenney2026dppe} also transform the values of multi-view transformers trained with their camera encodings, and RoVE~\cite{garciacastellanos2026rove} rotates the values of language models together with their keys, so that the value pathway depends on relative position.
\ours instead adds camera values to the heads of a pretrained model and leaves their logits unchanged.

\end{document}